\documentclass{article}

\usepackage{iclr2027_conference,times}
\usepackage{amsmath,amssymb,amsthm,mathtools}
\usepackage{booktabs}
\usepackage{array}
\usepackage{microtype}
\usepackage{graphicx}
\usepackage{subcaption}
\usepackage{float}
\usepackage{placeins}
\usepackage{xcolor}
\usepackage{enumitem}
\usepackage{url}
\usepackage{hyperref}

\newtheorem{theorem}{Theorem}
\newtheorem{proposition}[theorem]{Proposition}
\newtheorem{corollary}[theorem]{Corollary}
\newtheorem{lemma}[theorem]{Lemma}
\newtheorem*{twocandidatecorollary}{Corollary}
\theoremstyle{definition}

\theoremstyle{remark}
\newtheorem{remark}[theorem]{Remark}

\DeclareMathOperator{\ES}{ES}
\DeclareMathOperator{\Var}{Var}
\DeclareMathOperator{\KL}{KL}
\newcommand{\E}{\mathbb{E}}
\newcommand{\Pp}{\mathbb{P}}
\newcommand{\R}{\mathbb{R}}
\newcommand{\ind}{\mathrm{ind}}
\newcommand{\sync}{\mathrm{sync}}
\newcommand{\1}{\mathbf{1}}
\newcommand{\cP}{\mathcal{P}}
\newcommand{\cE}{\mathcal{E}}

\hypersetup{
  pdftitle={When Shared Inputs Prevent Heavy Tails from Slowing Model Selection: A Minimax Separation},
  pdfauthor={Tenghan Zhong},
  colorlinks=true,
  citecolor=blue,
  linkcolor=blue,
  urlcolor=blue
}

\title{When Shared Inputs Prevent Heavy Tails from Slowing Model Selection:\\ A Minimax Separation}

\author{Tenghan Zhong\\
University of Southern California\\
\texttt{tenghanz@usc.edu}}

\iclrfinalcopy

\begin{document}

\maketitle
\lhead{Accepted at ICLR 2027}

\begin{abstract}
Selecting among models with similar performance can require many
evaluations, especially when rare large losses affect their ranking.
We study how evaluating models on common inputs changes the optimal
rate of selection by Expected Shortfall (ES), the average loss over
a fixed upper-tail fraction, and what remains achievable from
independent evaluations.
For $K$ candidates and one reference, we characterize model selection under
synchronized evaluation on common inputs and independent evaluation, using the
same marginal loss distributions and $n$ observations per model.
The reference loss has a bounded $p$th moment, with $1<p<2$, while
differences between candidate and reference losses on the same input
have uniformly bounded $L^r$ norms, with $2\le r\le\infty$.
Over this class with fixed moment bounds, we establish matching
minimax rates for expected simple regret, defined as the expected ES
gap between the selected candidate and the best candidate.
The rates are $\sqrt{\log K/n}$ under synchronized evaluation and
$(\log K/n)^{\gamma(p,r)}$ under independent evaluation, where
$\gamma(p,r)=p(1-1/r)/(p+2-2p/r)<1/2$.
The slower minimax rate under independent sampling persists with
bounded loss differences, even when the reference distribution
and all population quantiles at the ES level are known.
In controlled experiments, we compare how many evaluations are
needed to select the best model with the same accuracy.
As models become closer in tail risk, this number grows faster
with independent samples than with shared inputs.
Comparisons on fixed distributions isolate the effect of sampling.
On held-out medical claims, synchronization raises correct-selection
probability from $0.144$ to $0.831$ at equal cost. We also find gains
on language model benchmarks and in selecting SPX option hedges.
These results guide evaluation design: coordinating inputs across
models can reduce the budget needed to achieve a given expected
ES gap from the best candidate.
\end{abstract}

\section{Introduction}
\label{sec:introduction}

Model evaluations can use separately sampled questions from the
same benchmark, or independently drawn simulation inputs.
Once these loss records have been collected, reevaluating all models
on a common sample may be impractical.
When planning a new evaluation, however, we can choose between
common inputs and a separate sample for each model.
We ask whether this choice changes the optimal rate of tail-risk model
selection at a fixed evaluation budget, and show that shared inputs can
yield a faster rate than independent evaluation even when the two
evaluation schemes use the same marginal loss distributions.

Common random numbers and paired comparisons exploit shared inputs
\citep{glasserman1992guidelines,chick2001new}, with selection
guarantees for means and bounded scores
\citep{saad2023covariance,lyu2026sysrs}.
We characterize the statistical cost of losing that pairing.
For absolute prediction error, a large outcome can make every
model's loss large.
If all predictions lie in a fixed bounded interval, however,
their absolute errors on the same input differ by at most the
width of that interval.
To compare models in settings where a few large errors can be costly,
we measure tail risk \mbox{by Expected Shortfall (ES)}, the average loss over
the worst $1-\alpha$ fraction of inputs for a fixed $\alpha\in(0,1)$.
Among $K$ candidates with losses $L_1,\ldots,L_K$, we seek the one
with the smallest ES.

To describe how candidate losses differ on the same input,
we use a reference model with loss $L_0$.
Subtracting its ES leaves the candidate ordering unchanged.
We assume that $L_0$ has a bounded $p$th moment, with $1<p<2$,
while the contrasts $L_j-L_0$ have uniformly bounded $L^r$ norms,
with $2\le r\le\infty$.
These conditions allow individual losses to have infinite variance,
while differences on the same input have uniformly bounded
second moments.

Synchronized evaluation observes all models on the same $n$ inputs,
whereas independent evaluation draws $n$ inputs separately for each
model.
We compare the two designs with the same marginal loss distributions
and $(K+1)n$ loss evaluations, including those of the reference.
Their performance is measured by simple regret, the ES gap between
the selected candidate and the best candidate.
Let $\mathfrak R_{\sync}(n,K)$ and $\mathfrak R_{\ind}(n,K)$ denote
the corresponding minimax expected regrets over the same class.
For any fixed positive moment bounds, $K\ge8$, and sufficiently
large $n/\log K$, matching upper and lower bounds give
\begin{equation}
  \begin{aligned}
    \mathfrak R_{\sync}(n,K)
    &\asymp \sqrt{\frac{\log K}{n}},\\
    \mathfrak R_{\ind}(n,K)
    &\asymp
    \left(\frac{\log K}{n}\right)^{\gamma(p,r)}.
  \end{aligned}
  \label{eq:intro-rates}
\end{equation}
Here $\gamma(p,r)=p(1-1/r)/(p+2-2p/r)<1/2$, and $\asymp$ denotes
comparison up to positive constants depending only on the fixed
class parameters.
Thus, even without pairs, $\gamma(p,r)$ exceeds $(p-1)/p$, the exponent
obtained from marginal moments alone; pairing raises it to $1/2$.

The inputs contributing to ES can differ across models.
To compare their tail risks, we use the Rockafellar--Uryasev (RU)
representation, which expresses relative ES as the expected
difference of scores evaluated at the respective population
quantiles \citep{rockafellar2000optimization}.
The contrast condition controls second moments of paired score
differences under synchronized evaluation.
Under independent evaluation, it controls the difference between
the candidate and reference winsorization biases. The bound on this
difference decays faster than the bounds obtained for individual biases
from marginal moments alone. Balancing this relative bias against
marginal sampling fluctuations yields the rate exponent $\gamma(p,r)$.
We also control the population RU objective error from estimating the quantiles, allowing atoms and nonunique minimizers without a density condition at the ES threshold. Together, these bounds support sequential evaluation procedures that
adaptively choose which candidates to evaluate and when to stop, while
guaranteeing a prescribed probability of selecting the best candidate.

Our experiments show that shared inputs increasingly reduce
the evaluations needed for reliable selection as models become
closer in tail risk.
Comparisons on fixed distributions show gains from sharing inputs
when both protocols select the candidate with the lowest empirical ES.
On held-out medical claims, at equal evaluation cost,
synchronization raises the probability of correct selection from
$0.144$ to $0.831$ and reduces mean simple regret from $4.227$
to $0.126$ in nominal dollars.
Comparisons without replacement on medical claims, language model
benchmarks, and SPX hedges show that sharing inputs can improve
selection at equal evaluation budgets.
When candidate losses have been collected separately,
subtracting the empirical reference ES computed on each candidate's
inputs can improve selection without new candidate evaluations.
This adjustment lowers mean regret on the medical evaluation and one
language model benchmark, but raises it on another.
\looseness=-1

\section{Two Evaluation Experiments}
\label{sec:setup}

Fix a tail level $\alpha\in(0,1)$ and write
$\tau=1-\alpha$. For $x\in\R$, write $x_+:=\max\{x,0\}$.
For integrable $Z$, ES has the
Rockafellar--Uryasev (RU) representation
\citep{rockafellar2000optimization,rockafellar2002conditional}
\begin{equation}
  \ES_\alpha(Z)
  =\inf_{t\in\R}\left\{t+\frac{1}{\tau}\E[(Z-t)_+]\right\}.
  \label{eq:es-definition}
\end{equation}
We evaluate $K$ candidate models, indexed by $[K]:=\{1,\ldots,K\}$,
and one reference model, all fixed before evaluation.
Let $L_j$ denote candidate $j$'s loss and $L_0$ the reference loss,
with joint law $P$ for $(L_0,\ldots,L_K)$.
For $j=0,\ldots,K$, let $\rho_j(P)$ denote model $j$'s ES.
For $j\in[K]$, let $\theta_j(P)$ denote its ES minus the reference ES.
We write $\rho_\star(P)$ for the smallest candidate ES and
$\mathcal J^\star(P)$ for the set of candidate indices attaining it:
\begin{equation}
  \begin{aligned}
  \rho_j(P)&=\ES_\alpha(L_j),
  &\theta_j(P)&=\rho_j(P)-\rho_0(P),\\
  \rho_\star(P)&=\min_{j\in[K]}\rho_j(P),
  &\mathcal J^\star(P)&=\operatorname*{arg\,min}_{j\in[K]}\rho_j(P).
  \end{aligned}
  \label{eq:relative-es-target}
\end{equation}
When the best candidate is unique, denote its index by $j^\star(P)$.
When $P$ is fixed, we suppress it from the notation.
Since ES is nonlinear, in general $\theta_j\ne\ES_\alpha(L_j-L_0)$.
Subtracting the reference ES leaves the candidate ordering unchanged.
The reference need not minimize ES; its role is to define the
loss contrasts below.

\paragraph{Moment assumptions.}
We impose the same moment bounds on the loss distributions
in both experiments.
Fix $1<p<2$ and $2\le r\le\infty$, with $1/\infty=0$.
For $M_0,B>0$, let $\cP_{K,p,r}(M_0,B)$ be the class of joint
laws of $(L_0,\ldots,L_K)$ satisfying
\begin{align}
  \E|L_0|^p &\le M_0,
  \label{eq:reference-moment}\\
  \max_{j\in[K]}\|L_j-L_0\|_{L^r} &\le B,
  \label{eq:contrast-moment}
\end{align}
where~\eqref{eq:contrast-moment} uses the essential-supremum norm
when $r=\infty$ and $\|X\|_{L^r}:=(\E|X|^r)^{1/r}$ otherwise.
Each contrast bound connects a candidate to the same reference.
The contrast bound concerns losses on the same input;
similar ES values alone do not imply it.
For absolute-error loss, predictions in a common interval of
width $B$ yield \eqref{eq:contrast-moment} with $r=\infty$
(Section~\ref{sec:evidence-soa}).

Because $r>p$, all model losses satisfy
\begin{equation}
  \max_{0\le j\le K}\|L_j\|_{L^p}
  \le M_0^{1/p}+B,
  \qquad
  \overline M:=(M_0^{1/p}+B)^p.
  \label{eq:derived-marginal-moment}
\end{equation}
Thus all ES values are finite and $\E|L_j-L_0|^2\le B^2$,
although marginal variances need not be uniformly bounded.
Class parameters are fixed across $K$ and sample size.
The cross-fitted estimators in Section~\ref{sec:mechanism} and the
adaptive procedures use known moment orders and bounds.
Conservative values may define a larger class.

The class permits discrete losses, atoms at the ES threshold,
and nonunique minimizers in the RU representation.
For $j=0,\ldots,K$, let $F_{L_j}(t):=\Pp(L_j\le t)$ and
$q_j:=\inf\{t:F_{L_j}(t)\ge\alpha\}$ be the lower generalized
$\alpha$-quantile.
This quantile minimizes the RU objective
in~\eqref{eq:es-definition} for $Z=L_j$.

\paragraph{Synchronized evaluation.}
Synchronized evaluation draws $n$ independent loss vectors
with law $P$, each containing the reference and all candidate
losses on one common input:
\begin{equation}
  \cE_{\sync,n}(P)=P^{\otimes n}.
  \label{eq:sync-experiment}
\end{equation}

\begin{figure}[!htbp]
  \centering
  \includegraphics[width=0.98\textwidth,trim=0 5bp 0 4bp,clip]{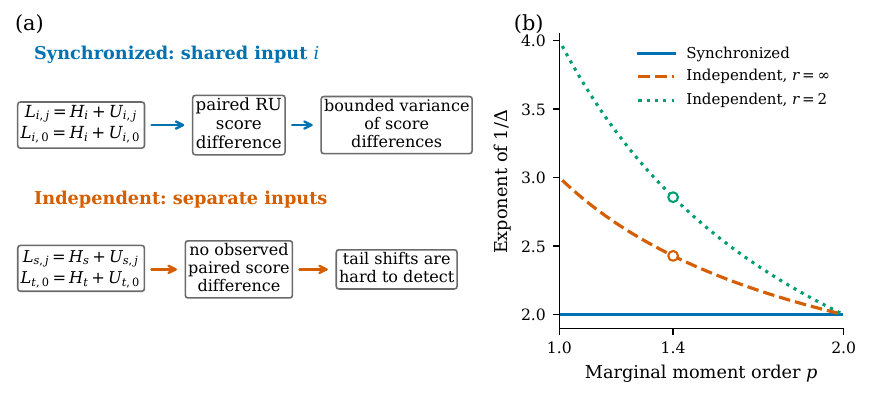}
  \caption{Why shared inputs change sample complexity. \textbf{(a)} For
  input $i$, $L_{i,j}=H_i+U_{i,j}$ combines shared variation
  $H_i$ with model-specific variation $U_{i,j}$.
  Under the contrast bound, paired RU score differences have bounded variance.
  With separately sampled inputs $s$ and $t$ for the candidate
  and reference, respectively, the lower-bound tail shifts are
  hard to detect from these samples.
  \textbf{(b)} For a common positive ES gap $\Delta>0$, fixed $K$, and a fixed
  target probability of correct selection, evaluation counts scale as
  $\Delta^{-2}$ (synchronized) and $\Delta^{-1/\gamma(p,r)}$ (independent),
  up to logarithmic factors. The vertical axis shows these exponents;
  circles mark $p=1.4$, and all exponents converge to $2$ as $p\uparrow2$.}
  \label{fig:observation-phase}
\end{figure}

\paragraph{Independent evaluation.}
Let $P_j$ denote the marginal law of $L_j$ for $j=0,\ldots,K$.
Independent evaluation draws $n$ observations per model,
independently across models:
\begin{equation}
  \cE_{\ind,n}(P)
  =P_0^{\otimes n}\otimes\bigotimes_{j=1}^K P_j^{\otimes n}.
  \label{eq:ind-experiment}
\end{equation}
Selectors observe only the sampled losses, without the underlying
inputs or labels.
Proposition~\ref{prop:product-projection} gives an equivalent description:
the reference obeys the $p$-moment bound, and each candidate marginal
admits a coupling with it whose difference has $L^r$ norm at most $B$.
Thus the contrast constraint restricts the marginals even without
observed pairs.
Both experiments use $N=(K+1)n$ loss evaluations with the same
marginals and target (Figure~\ref{fig:observation-phase}).

\paragraph{Fixed-budget selection risk.}
For a distribution class $\cP$ and $\mathsf e\in\{\sync,\ind\}$,
at fixed $n$, let $\widehat j$ range over measurable selectors taking values in $[K]$
and using the observations from experiment $\mathsf e$, with an optional
independent random seed.  The minimax expected simple regret is
\begin{equation}
  \mathfrak R_{\mathsf e}(n,K;\cP)
  :=\inf_{\widehat j}\sup_{P\in\cP}
  \E_{\cE_{\mathsf e,n}(P)}
  \bigl[\rho_{\widehat j}(P)-\rho_\star(P)\bigr].
  \label{eq:fixed-budget-risk}
\end{equation}
For instance $P$, $\Pp_P$ and $\E_P$ include randomness from
both sampling and the algorithm.

In the fixed-confidence analysis, procedures adapt sampling and
stop once they can guarantee a prescribed probability of correct
selection.  Each model evaluation costs one unit
(Appendix~\ref{app:formal-setup}).

We write $\1_A$ for the indicator of an event $A$.
Throughout, $a_n\lesssim b_n$ denotes an inequality up to a constant
depending only on the fixed class parameters.
In the fixed-confidence bounds, $\widetilde O$ and
$\widetilde\Theta$ additionally suppress logarithmic and
iterated-logarithmic factors.

\section{Main Minimax Results}
\label{sec:main-results}

The comparison is governed by
\begin{equation}
  \gamma(p,r)
  :=\frac{p(1-1/r)}{p+2-2p/r}
  <\frac12.
  \label{eq:gamma-main}
\end{equation}
The strict inequality holds throughout $1<p<2$ and $2\le r\le\infty$.
It is the exponent obtained by balancing the tail bias and stochastic
error under independent sampling.

For fixed $M_0$ and $B$, we abbreviate
$\cP_{K,p,r}(M_0,B)$ as $\cP_{K,p,r}$.

\begin{theorem}[Minimax regret rates]
\label{thm:main-fixed-budget}
Fix $\alpha\in(0,1)$, $1<p<2$, $2\le r\le\infty$, and $M_0,B>0$.
There are constants $c_{\mathrm{up}},c_{\mathrm{low}},c,C>0$,
depending only on $(\alpha,p,r,M_0,B)$, such that the following bounds
hold.  For $K\ge1$ and $n\ge c_{\mathrm{up}}\log(2K)$,
\begin{align}
  \mathfrak R_{\sync}(n,K;\cP_{K,p,r})
  &\le C\sqrt{\frac{\log(2K)}{n}},
  \label{eq:main-sync-upper}\\
  \mathfrak R_{\ind}(n,K;\cP_{K,p,r})
  &\le C\left(\frac{\log(2K)}{n}\right)^{\gamma(p,r)}.
  \label{eq:main-ind-upper}
\end{align}
For $K\ge8$ and $n\ge c_{\mathrm{low}}\log K$,
\begin{align}
  \mathfrak R_{\sync}(n,K;\cP_{K,p,r})
  &\ge c\sqrt{\frac{\log K}{n}},
  \label{eq:main-sync-lower}\\
  \mathfrak R_{\ind}(n,K;\cP_{K,p,r})
  &\ge c\left(\frac{\log K}{n}\right)^{\gamma(p,r)}.
  \label{eq:main-ind-lower}
\end{align}
The upper and lower bounds match for $K\ge8$ whenever both
sample-size conditions hold.
The independent lower bound also holds when selectors are
additionally given $P_0$ and the lower generalized quantiles
$(q_j)_{j=0}^K$.
\end{theorem}

\paragraph{Interpretation and scope.}
The theorem compares worst-case selection under the same
moment constraints.
The independent lower bound remains valid when $P_0$ and
$(q_j)_{j=0}^K$ are known
(Appendix~\ref{app:known-quantiles}), so the exponent gap is not due
to estimating the reference distribution or the ES thresholds.
Under the conditions for matching bounds in
Theorem~\ref{thm:main-fixed-budget}, writing $N=(K+1)n$ gives
\begin{align}
  \mathfrak R_{\sync}(n,K;\cP_{K,p,r})
  &\asymp\sqrt{\frac{K\log K}{N}},
  \qquad
  \mathfrak R_{\ind}(n,K;\cP_{K,p,r})
  &\asymp\left(\frac{K\log K}{N}\right)^{\gamma(p,r)}.
  \label{eq:total-budget-rates}
\end{align}
Since $\gamma(p,r)<1/2$, the budget required to achieve a
smaller worst-case expected regret grows faster under
independent evaluation.

The lower-bound restriction $K\ge8$ in
Theorem~\ref{thm:main-fixed-budget} comes from the multi-hypothesis
testing step. For $K=2$, the existing upper bounds and binary
testing give matching rates $n^{-1/2}$ and $n^{-\gamma(p,r)}$
under synchronized and independent evaluation, respectively,
on the same fixed moment class.
Both protocols use $3n$ loss evaluations.
These rates also hold for nonnegative losses when the reference
marginal and all three population quantiles are known
(Appendix~\ref{app:two-candidates}).

Pairing each candidate with the reference on its own independently
sampled inputs suffices for the square-root rate
(Corollary~\ref{cor:reference-pairing}).
With $n$ observations per candidate, this uses $2Kn$ loss
evaluations.
Full synchronization uses $(K+1)n$ by evaluating the reference
only once per shared input.
With bounded contrasts, ranking candidates by empirical
ES on the common sample attains the synchronized expected-regret
rate without sample splitting or moment-dependent tuning
(Corollary~\ref{cor:empirical-sync}).

\section{Why the Observation Protocol Changes the Rate}
\label{sec:mechanism}

To see how pairing helps, write $L_j=H+U_j$ and $L_0=H+U_0$,
where $H$ is a common loss component and $U_j,U_0$ are the
model-specific terms. The common component cancels in $L_j-L_0$,
leaving $U_j-U_0$ with bounded second moment. The two models can
incur their largest losses on different inputs, so we compare their
RU scores at their respective quantiles.

\paragraph{Paired scores yield the square-root rate.}
The RU score is
\begin{equation}
  \ell(z,t)=t+\tau^{-1}(z-t)_+.
  \label{eq:mechanism-ru-score}
\end{equation}
At population quantiles, $\E\ell(L_j,q_j)=\ES_\alpha(L_j)$.
The paired score difference is
\begin{equation}
  D_j=\ell(L_j,q_j)-\ell(L_0,q_0).
  \label{eq:mechanism-sync-score}
\end{equation}
The positive-part map is one-Lipschitz, so
\begin{equation}
  |D_j|
  \le \tau^{-1}|L_j-L_0|
      +(1+\tau^{-1})|q_j-q_0|.
  \label{eq:mechanism-cancellation}
\end{equation}
The contrast bound and the uniform quantile bound
implied by~\eqref{eq:derived-marginal-moment} give uniformly bounded
second moments for paired score differences, even when individual
scores have no such bound.

Both estimators use two-fold cross-fitting: quantiles are fitted
on one fold and scores evaluated on the other.
This keeps the evaluation data independent of quantile fitting,
so concentration bounds apply conditional on the fitted quantiles.
The symmetric versions average both directions
(Appendix~\ref{app:estimator-refinements}).
Let $m=\lfloor n/2\rfloor$ and
$Q:=1+(\overline M/\min\{\alpha,\tau\})^{1/p}$.
For $j=0,\ldots,K$, let $\widehat q_j$ be an empirical RU minimizer
over $[-Q,Q]$ on the fitting fold, and write $L_{i,j}$ for
evaluation-fold losses.
On the shared evaluation inputs, we estimate $\theta_j$ by
\[
  \widehat\theta_j^{\mathrm{sync}}
  :=\frac1m\sum_{i=1}^m\operatorname{clip}_{H_K}\!\left(
  \ell(L_{i,j},\widehat q_j)-\ell(L_{i,0},\widehat q_0)\right).
\]
Here $\operatorname{clip}_{H_K}$ truncates to $[-H_K,H_K]$, with
$H_K\asymp\sqrt{n/\log(2K)}$ up to fixed class constants.
The second-moment bound controls clipping bias; Bernstein's inequality
controls the maximum fluctuation of the clipped averages across candidates.
Together they give the $\sqrt{\log(2K)/n}$ rate.

\paragraph{Independent sampling creates a bias--variance tradeoff.}
Without observed pairs, we estimate the candidate and reference
score means separately:
\[
  \widehat\theta_j^{\mathrm{ind},T}
  :=\frac1m\sum_{i=1}^m\ell(L_{i,j}\wedge T,\widehat q_j)
  -\frac1m\sum_{i=1}^m\ell(L_{i,0}\wedge T,\widehat q_0),
\]
where $T>0$ is the winsorization threshold and
$z\wedge T:=\min\{z,T\}$.

For $T\ge2Q+1$, conditional on the fitting data, the expected
maximum absolute deviation of the evaluation-fold score averages
from their conditional means is
\begin{equation}
  O\!\left(T^{1-p/2}\sqrt{\frac{\log(2K)}{n}}
  +T\frac{\log(2K)}{n}\right).
  \label{eq:mechanism-ind-variance}
\end{equation}
For $Z=L_j$ or $L_0$, winsorization above the population
$\alpha$-quantile reduces ES by $\tau^{-1}\E(Z-T)_+$.
Each reduction depends only on its marginal, so we can compare
the two under the joint law $P$ even when the samples are unpaired.
With $a:=p(1-1/r)$, H\"older's and Markov's inequalities give
\begin{equation}
  \begin{aligned}
  \left|\E(L_j-T)_+-\E(L_0-T)_+\right|
  &\le \|L_j-L_0\|_{L^r}
      \Pp\!\left(\max(L_j,L_0)>T\right)^{1-1/r}
  \lesssim T^{-a}.
  \end{aligned}
  \label{eq:mechanism-ind-bias}
\end{equation}
For fixed $p$, a larger contrast moment order
$r$ improves this bias bound through the exponent $a$.
Balancing the relative winsorization bias $T^{-a}$ with the sampling
term $T^{1-p/2}\sqrt{\log(2K)/n}$ gives
\begin{equation}
  T\asymp
  \left(\frac{n}{\log(2K)}\right)^{1/d},
  \qquad
  d=p+2-\frac{2p}{r}.
  \label{eq:mechanism-threshold}
\end{equation}
Both terms then have order $(\log(2K)/n)^{\gamma(p,r)}$;
the remaining Bernstein term $T\log(2K)/n$ is smaller.
Marginal moments alone would give the weaker bound
$(\log(2K)/n)^{(p-1)/p}$.
The contrast bound improves the exponent to
$\gamma(p,r)>(p-1)/p$, even without observed pairs.

\paragraph{Quantile fitting and selection.}
For both estimators, we control the increase in the population
RU objective caused by fitting the quantile.
For an integrable loss $Z$, write $G_Z(t):=\E\ell(Z,t)$.
Since $G_{L_j}(q_j)=\rho_j$, the increase for model $j$ is
$e_j:=G_{L_j}(\widehat q_j)-\rho_j\ge0$, for $j=0,\ldots,K$.
Conditional on the fitting data, the untruncated score difference
between candidate $j$ and the reference has mean $\theta_j+e_j-e_0$.
Lemma~\ref{lem:ru-excess} controls these excesses by uniform
concentration of the empirical distribution functions:
\[
  \E\max_{0\le j\le K}e_j
  \lesssim \sqrt{\frac{\log(2K)}n}.
\]
This square-root contribution preserves both rates, since the
independent error bound is slower.
The argument accommodates atoms and nonunique population RU minimizers.

For either procedure, let $\widehat\theta_j$ denote the final estimate
after averaging the two fold directions.  Select
$\widehat j\in\operatorname*{arg\,min}_{j\in[K]}\widehat\theta_j$,
with a fixed rule for ties.  Then
\[
  \rho_{\widehat j}-\rho_\star
  \le 2\max_{j\in[K]}|\widehat\theta_j-\theta_j|.
\]
Thus the uniform estimation bounds give
\eqref{eq:main-sync-upper} and \eqref{eq:main-ind-upper}.

\paragraph{Lower bounds for the two sampling designs.}
The two lower bounds use different hard families within the same class.
Let $\Delta>0$ denote the common positive ES gap.
Under synchronized sampling, for a fixed residual-noise scale $\sigma$,
a local paired perturbation of size $u$ changes relative ES by order
$\sigma u$ and has per-observation Kullback--Leibler (KL) divergence
of order $u^2$, so Fano's inequality yields \eqref{eq:main-sync-lower}.
Under independent sampling, moving a rare tail component of mass $\pi$
and scale $s_{\mathrm{tail}}$ by $b$ gives an ES difference of order
$\pi b$ and per-observation KL divergence of order at most
$\pi b^2/s_{\mathrm{tail}}^2$.
Choosing $\pi s_{\mathrm{tail}}^p\asymp1$ and
$\pi b^r\asymp1$ for $r<\infty$ (with $b\asymp1$ for $r=\infty$) yields
\begin{equation}
  \Delta\asymp s_{\mathrm{tail}}^{-a},
  \qquad
  \text{per-observation KL}\lesssim s_{\mathrm{tail}}^{-d}
  \asymp \Delta^{1/\gamma(p,r)}.
  \label{eq:mechanism-information}
\end{equation}
Fano's inequality gives a regret lower bound of order $\Delta$
when $n\Delta^{1/\gamma(p,r)}$ is a sufficiently small multiple of
$\log K$.  This yields~\eqref{eq:main-ind-lower}.
For the known-quantile version, the construction in
Appendix~\ref{app:known-quantiles} assigns mass
$1-\pi>\alpha$ to zero in every nonnegative marginal,
fixing all population $\alpha$-quantiles at zero.
The reference marginal is identical across hypotheses,
while only the special candidate's positive-tail shape changes.
The ES gap and KL upper bound retain the scaling
in~\eqref{eq:mechanism-information}.
This yields the same independent lower bound when the
reference distribution and population quantiles are known.
\looseness=-1

\paragraph{Adaptive fixed-confidence selection.}
Under fixed confidence, we prescribe a target probability of
correct selection and ask how many evaluations suffice in expectation.
The deviation bounds in Appendices~\ref{app:sync-upper}
and~\ref{app:ind-upper} let us eliminate candidates without
knowing the ES gaps in advance.
On a unique-best instance with $K\ge2$, let $\Delta_j:=\rho_j-\rho_{j^\star}$,
and write $N_{\sync}$ and $N_{\ind}$ for the random total
evaluation costs at stopping.
For $\delta\in(0,1/4)$, the restarted elimination procedures in
Appendix~\ref{app:fixed-confidence-upper} select the best candidate
with probability at least $1-\delta$ and achieve, up to logarithmic
and iterated-logarithmic factors in $K$, $1/\delta$, and the
inverse positive gaps,
\begin{equation}
  \E_PN_{\sync}=\widetilde O\!\left(\sum_{j\ne j^\star}\Delta_j^{-2}\right),
  \qquad
  \E_PN_{\ind}=\widetilde O\!\left(\sum_{j\ne j^\star}
  \Delta_j^{-1/\gamma(p,r)}\right).
  \label{eq:adaptive-summary}
\end{equation}
For every sufficiently small gap vector, we construct a synchronized instance
with a matching lower bound.  The independent lower bound matches equal or
comparable gaps.  Extending the latter to
heterogeneous gaps and optimizing the logarithmic factors remain open.

\section{Empirical Evidence}
\label{sec:evidence}

The experiments serve four purposes.
First, controlled scaling experiments use each protocol's
lower-bound family (Appendix~\ref{app:fixed-budget-lower})
to examine the predicted scaling of evaluation budgets with
the ES gap.
Second, fixed-distribution comparisons isolate the effect of
synchronization by holding the loss distribution, empirical ES
selector, and evaluation budget fixed across protocols.
Third, we extend this comparison to medical claims, language models,
and SPX hedges to test whether shared inputs improve selection at
finite budgets.
Finally, when candidate losses have already been collected
independently, we examine how adding reference evaluations
on those same inputs affects selection.

For synchronized i.i.d. data with bounded contrasts,
empirical ES attains square-root regret using all data,
without sample splitting or moment-dependent tuning
(Corollary~\ref{cor:empirical-sync},
Appendix~\ref{app:empirical-es}).
Appendix~\ref{app:baselines} compares estimators and reports gains
from winsorizing independent data.

\subsection{Controlled Scaling and Fixed-Distribution Comparisons}
\label{sec:evidence-controlled}

To test how the required evaluation budget varies with the ES gap,
we compare the protocols on their respective hard families under
the same fixed moment bounds. Over the tested range, the budget
needed for 90\% correct selection grows faster under independent
sampling as the ES gap shrinks.

We fix $K=8$, $p=1.4$, $\alpha=0.95$, and $r=\infty$.
Let PCS denote the probability of correct selection.
On these equal-gap families,
$\rho_{\widehat j}-\rho_\star=\Delta\1_{\{\widehat j\ne j^\star\}}$, so
$\E[\rho_{\widehat j}-\rho_\star]=\Delta(1-\mathrm{PCS})$.

\begin{figure}[!htbp]
  \centering
  \includegraphics[width=\textwidth]{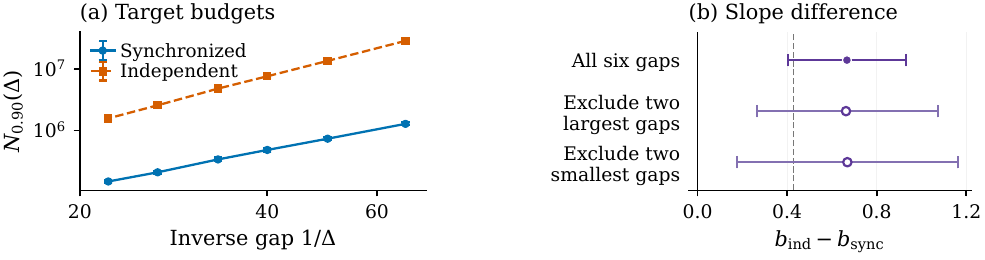}
  \caption{Controlled scaling for $r=\infty$.
  \textbf{(a)} Total budget $N_{0.90}(\Delta)$ for 90\% correct
  selection on each protocol's hard family.
  \textbf{(b)} Difference $b_{\ind}-b_{\sync}$ in fitted budget
  slopes using all six ES gaps (filled marker) or excluding the
  two largest or two smallest gaps (open markers).
  These overlapping fits check sensitivity to the gap range.
  All three intervals lie above zero, indicating faster budget
  growth under independent sampling as the ES gap decreases.
  Error bars derive from simultaneous 95\% PCS bands.
  The vertical dashed line in (b) marks the asymptotic difference
  $17/7-2=3/7$.}
  \label{fig:confirmatory-summary}
\end{figure}

For each protocol, we estimate the total budget $N_{0.90}(\Delta)$
needed for 90\% correct selection at each of six prespecified gaps.
We fit $\log N_{0.90}(\Delta)$ against $\log(1/\Delta)$ by least squares.
Separate preliminary simulations select five budgets per protocol
and gap, with 8,000 replications then run at each budget.
Simultaneous PCS confidence bands yield 95\% intervals for the
slopes and their difference (Appendix~\ref{app:direct-slope-comparison}).
Appendix~\ref{app:confirmatory-results} reports the $r=2$ experiment.

The synchronized and independent slopes are $1.969$ and $2.636$,
with difference $0.667$ and 95\% interval $[0.405,0.933]$.
The difference intervals also lie above zero when the two largest
or two smallest gaps are excluded
(Figure~\ref{fig:confirmatory-summary}(b)).
The independent slope interval $[2.509,2.769]$ lies above
the predicted asymptotic exponent $17/7$.
At the tested tail scales $s_{\mathrm{tail}}\in[2.046,4.490]$,
the unit tail shift and population quantile thresholds remain
appreciable relative to $s_{\mathrm{tail}}$ and affect how the score
variances change with the gap.
We therefore compute the full RU-score variances at the
population quantiles of the best and a suboptimal candidate.
For independent sample means, the variance of their difference
is the summed score variance divided by the sample size.
Keeping its standard deviation proportional to the ES gap
therefore gives a sample-size proxy: the summed score variance
divided by the squared gap.
Over the same six gaps, this proxy has slope $2.658$, close to
the observed $2.636$, supporting a finite-gap explanation
(Appendix~\ref{app:direct-slope-comparison}).
Because the scaling experiments use different hard families,
we next hold the loss distribution, selector, and budget fixed.
Synchronization improves selection in both comparisons below.

\paragraph{Sampling comparisons on fixed distributions.}
Both comparisons use $K=8$, $\Delta=0.03$, $n=1{,}024$, and the
same empirical ES selector across protocols.
For a mixture from the independent lower bound, synchronization raises
PCS from $0.134$ to $0.786$; all failed synchronized samples lack a
rare tail observation.
To rule out perfect identification from a single tail observation,
a second mixture uses bounded random loss differences with overlapping
distributions.
Synchronization lowers mean regret from $0.02595$ to $0.02310$,
a paired reduction of $0.00285$ with a 95\% confidence interval
(CI) of $[0.00180,0.00387]$.
Appendix~\ref{app:same-dgp} gives both constructions and summarizes the results.

\subsection{Medical Insurance Claims Case Study}
\label{sec:evidence-soa}

To test whether the advantage of shared inputs extends to a real
prediction task, we use the public Group Medical Insurance Database
from the Society of Actuaries (SOA) \citep{soa2004medical}, training on 1997 data,
choosing the budget on 1998 data, and evaluating on held-out 1999 data.
We compare seven fixed configurations of histogram gradient boosting
using the $0.95$ ES of absolute prediction error, with the 1997
empirical median as reference.

Predictions are clipped to the range from zero to the largest 1997
outcome, while outcomes remain unclipped.  Writing $Y$ for annual paid
charges, $X$ for the predictor vector, and $\widehat m_j(X)$ for
forecast $j$, the reverse triangle inequality
$\bigl||Y-\widehat m_j(X)|-|Y-\widehat m_0(X)|\bigr|
\le |\widehat m_j(X)-\widehat m_0(X)|$ shows that this setting satisfies
the theorem's contrast condition with $r=\infty$. On the 1999 empirical population, paired RU score differences have variances only
$1.27\times10^{-5}$--$1.76\times10^{-5}$ of the corresponding
summed marginal variances.
Synchronization improves PCS and mean regret with and without replacement
(Table~\ref{tab:soa-main}).
With replacement, the mean regret reduction is $4.101$ nominal
dollars (paired 95\% CI $[3.792,4.416]$).
Without replacement, synchronized PCS rises from $0.447$ at $n=512$
to $0.968$ at $n=32{,}768$. Across the tested budgets, independent
PCS ranges from $0.139$ to $0.161$, close to the $1/7$ baseline for
uniform guessing (Appendix~\ref{app:evaluation-costs}).

\begin{table}[!htbp]
  \centering
  \caption{Medical claims: $K=7$, $n=8{,}192$, and $\alpha=0.95$.
  Regret is in nominal dollars.
  Counts match within each design: $(K+1)n$ loss observations
  with replacement, including the reference, and $Kn=57{,}344$
  distinct candidate--input evaluations without replacement.}
  \label{tab:soa-main}
  \begin{tabular}{llcc}
    \toprule
    Sampling & Protocol & PCS & Mean simple regret \\
    \midrule
    With replacement & Synchronized & 0.831 & 0.126 \\
                     & Independent  & 0.144 & 4.227 \\
    \midrule
    Without replacement & Synchronized & 0.811 & 0.159 \\
                        & Independent  & 0.161 & 4.298 \\
    \bottomrule
  \end{tabular}
\end{table}

The selection advantage persists with a one-dollar ES tolerance,
which includes both leading models ($0.530$ dollars apart). At $n=8{,}192$ without
replacement, the probability of selecting within this tolerance
rises from $0.296$ under independent sampling to $0.969$ under
synchronization (Appendix~\ref{app:evaluation-costs}).

\subsection{Language Model Evaluation}
\label{sec:evidence-llm}

\begin{figure}[!htbp]
  \centering
  \includegraphics[width=0.94\textwidth]{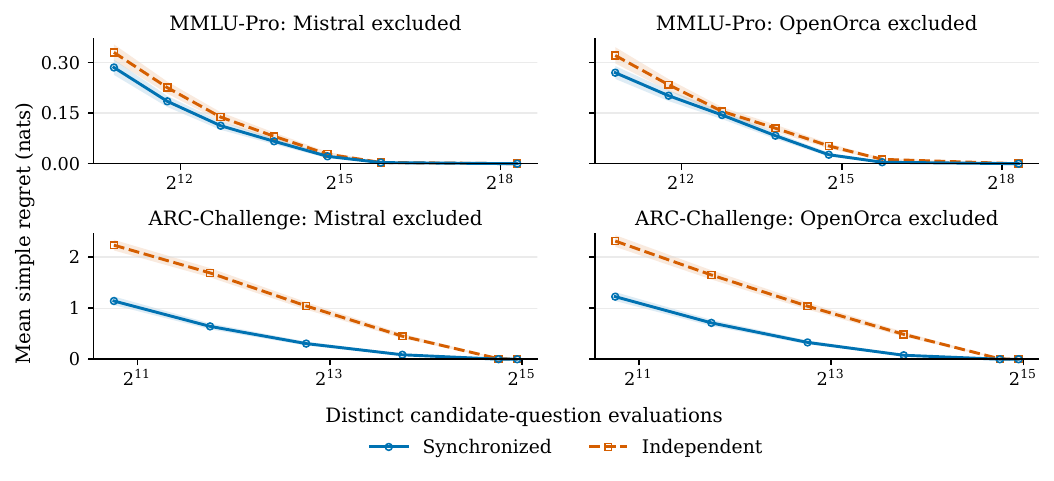}
  \caption{Language model selection without replacement.
  Within each panel, lower regret at the same budget indicates
  selection closer to the best candidate in ES.
  Both protocols rank the $K=27$ non-reference candidates by empirical ES
  using candidate losses only. Each marker shows mean regret at a tested
  budget of $Kn$ distinct candidate--question evaluations, with $n$
  questions per candidate. Budget ranges and vertical scales differ
  between benchmark rows.
  Shading shows pointwise 95\% percentile-bootstrap intervals from
  1,000 replications.}
  \label{fig:llm-without-replacement}
\end{figure}

We use Open LLM Leaderboard records for 28 instruction-tuned
models (7--9 billion parameters) on MMLU-Pro and ARC-Challenge
\citep{wang2024mmlupro,clark2018arc,hfopenllm}.
We consider two reference configurations, using Mistral and OpenOrca
in turn; in each, the reference is excluded from the corresponding
pool of 27 candidate models.
We select by the $0.95$ ES of the correct answer's negative log
probability after normalizing over answer options, emphasizing
questions on which that probability is low.
Here questions are the evaluation inputs: candidates share sampled
questions under synchronization and sample questions independently otherwise
(Figure~\ref{fig:llm-without-replacement}).

Synchronization lowers mean regret in both ARC-Challenge settings
at $n=512$, from $0.451$ to $0.087$ (Mistral excluded) and from
$0.487$ to $0.078$ (OpenOrca excluded). At $n=2{,}048$ on MMLU-Pro,
mean regret falls from $0.01291$ to $0.00432$ with OpenOrca excluded.
With Mistral excluded, both mean regrets are below $0.004$ and the
difference interval includes zero. Appendices~\ref{app:llm-benchmarks}
and~\ref{app:evaluation-costs} give sampling details and intervals.

\FloatBarrier
\subsection{SPX Option Hedging}
\label{sec:evidence-spx}

SPX hedging gives a case where we can identify the common loss term
$H$ in Section~\ref{sec:mechanism} and check its relevance to ES
selection. On each of $1{,}925$ OptionMetrics dates, five fixed one-day
delta rules hedge the same short call. Its value change cancels in
same-date loss differences. At full-panel quantiles, the two leading
rules' paired RU-score difference has variance $0.099$ times the sum
of their marginal score variances.

Both protocols rank by empirical $0.95$-ES on $400$ dates per rule
sampled without replacement, shared or drawn independently
($2{,}000$ rule--date evaluations). At the same budget, sharing dates
brings the selected hedge's ES closer, on average, to the lowest ES on
the full panel. The mean gap falls from $2.171$ to $0.870$ bp of initial
index notional (paired reduction $1.301$ bp, 95\% interval $[1.231,1.379]$
conditional on the panel).
Appendix~\ref{app:spx-hedging} gives the cost checks.

\subsection{Reference Evaluation on Existing Inputs}
\label{sec:evidence-reference}

When candidate losses have already been collected independently,
we ask whether evaluating the reference on those same inputs can
recover some of the benefit of pairing.
For i.i.d. pairs, Corollary~\ref{cor:reference-pairing} gives the
square-root rate using clipped, cross-fitted RU scores.
Here we subtract a separate reference ES estimate, computed on each
candidate's inputs, from that candidate's empirical ES.

With complete reference evaluation, equal-size samples from one
reference population give ES estimates with equal expectations.
Subtracting their difference preserves gap bias and changes mean
squared error by its variance minus twice its covariance with
the unadjusted gap error.

On separate medical samples ($n_0=8{,}192$ per candidate), reference
completion lowers mean regret from $4.430$ to $1.991$ using only
reference evaluations. At $5\%$ of the cost per candidate evaluation,
the added cost is $4.92\%$ of the initial budget. The adjustment lowers
mean regret in both \mbox{ARC-Challenge} settings and raises it in both
MMLU-Pro settings. On MMLU-Pro it increases the variance of the closest
ES-gap estimate even at fixed population quantiles
(Appendix~\ref{app:evaluation-costs}).

\section{Related Work}
\label{sec:related-work}

\paragraph{Paired selection and model similarity.}
Best-arm identification studies fixed-budget and fixed-confidence selection
\citep{audibert2010best,garivier2016optimal}.
The closest results with joint observations exploit dependence across models:
\citet{saad2023covariance} use the variance of jointly observed coordinate
differences, while Synchronized Successive Rejects (SySRs) uses paired
evaluations for best-model identification with bounded scores
\citep{lyu2026sysrs}.
\citet{kim2025locally} construct confidence sets for coordinates with the
smallest means, with local minimax guarantees and a robust finite-variance
variant.
These works exploit joint observations for selection based on means or bounded
scores. We instead establish matching minimax rates for synchronized and
independent evaluation over the same heavy-tailed ES class, characterizing
the cost of losing pairing.

\paragraph{Budgets and observation design.}
\citet{zhou2025speeding} combine adaptive evaluation and low-rank
factorization to select language model configurations by average score.
Anchor Points selects representative examples \citep{vivek2024anchor};
tinyBenchmarks uses small evaluation sets and item response theory
\citep{maiapolo2024tinybenchmarks}.
Multiple-Prediction-Powered Inference (MultiPPI) chooses which variables to
observe jointly and how to allocate samples to estimate a linear function
of their means \citep{cowenbreen2026multiprediction}, with minimax guarantees
under finite variances and known covariance.
These works reduce evaluation cost through adaptive allocation or additional
structure. Our comparison instead fixes the marginals, target, and observations
per model, and asks how synchronized versus independent sampling changes the
minimax ES selection rate.

\paragraph{Heavy-tailed means and tail risk.}
Robust estimation and selection under heavy-tailed moment assumptions are
established for means and conditional value at risk (CVaR)
\citep{bubeck2013heavy,prashanth2020cvar,kagrecha2020robust}.
For independent arms, \citet{agrawal2020tailrisk} establish asymptotically
optimal fixed-confidence identification as the error probability tends to zero.
\citet[Remark~5]{holland2021riskaverse} explain how validation through the
Rockafellar--Uryasev objective avoids local quantile regularity conditions,
with bounds depending on the second moment of its score.
\citet{bartl2024es} study robust nonparametric ES estimation, and
\citet{dufour2025dependent} develop inference for differences of distribution
functionals from dependent and overlapping samples.
Our synchronized analysis controls the second moment of the paired
score difference, even when marginal scores have no uniform
second-moment bound.

\section{Scope and Conclusion}
\label{sec:conclusion}

Expected Shortfall (ES) depends only on marginal losses, but its minimax
selection rate also depends on the observation protocol.
At equal evaluation budgets, independent sampling cannot attain the
synchronized rate uniformly over the same moment class, even with
bounded contrasts, a known reference marginal, and known quantiles.
Pairing each candidate with a reference suffices for the square-root
rate, and full synchronization reuses reference evaluations across
candidates. Shared evaluation dates also lower ES regret in the SPX
experiment. These results suggest preserving input-level pairing
when paired score differences have stronger moment bounds than
marginal scores.

\paragraph{Limitations.}
Our theory assumes fixed candidates and i.i.d.\ sampling. Cross-fitted
and adaptive procedures use known moment orders and bounds, with constants
worsening as $\alpha\uparrow1$. Synchronization requires coordination and
can reduce distinct inputs at a fixed budget.

\phantomsection\label{body:end}
\subsection*{AI Disclosure Statement}

During the preparation of this manuscript, generative AI tools were used
for language editing, preliminary literature search, coding and
debugging, and checking mathematical derivations. All text, code,
references, and mathematical arguments were independently reviewed
and verified by the author, who takes full responsibility for the
final content of this work.

\subsection*{Ethics Statement}

The medical insurance analysis uses a public historical dataset released by
the Society of Actuaries. We use no claimant identifiers and report only
aggregate model-evaluation results. The findings are specific to this
historical dataset and should not be interpreted as current medical-cost
estimates or clinical evidence.

\subsection*{Reproducibility Statement}

The appendices provide complete proofs and describe the experimental protocols.
The arXiv source package contains the \LaTeX{} source and figures.
Code and results for selected experiments are available at
\url{https://github.com/TenghanZhong/shared-inputs-es-selection}.
References below to the supplement refer to the archive accompanying
the ICLR submission at \url{https://openreview.net/forum?id=X16MrjIOW8}.
Appendix~\ref{app:spx-hedging} gives the additional SPX protocol and
describes its OptionMetrics inputs.

\appendix
\section{Reader's Guide and Proof Map}
\label{app:roadmap}

Appendix~\ref{app:formal-setup} fixes the decision criteria, and
Appendix~\ref{app:preliminaries} collects lemmas shared by the two fixed-budget
upper bounds.  The proof paths for the main results are:
\begin{center}
\small
\setlength{\tabcolsep}{4pt}
\begin{tabular}{
  >{\raggedright\arraybackslash}p{0.24\linewidth}
  >{\raggedright\arraybackslash}p{0.29\linewidth}
  >{\raggedright\arraybackslash}p{0.39\linewidth}}
  \toprule
  Claim & Upper bound or procedure & Lower-bound proof \\
  \midrule
  Synchronized fixed-budget rate
    & Appendix~\ref{app:sync-upper}
    & Appendix~\ref{app:fixed-budget-lower}: noisy-contrast family \\
  Independent fixed-budget rate
    & Appendix~\ref{app:ind-upper}
    & Appendix~\ref{app:fixed-budget-lower}: remote-tail family \\
  Each candidate paired with the reference
    & Appendix~\ref{app:reference-pairing}
    & Appendix~\ref{app:reference-pairing} \\
  Adaptive fixed-confidence upper bounds
    & Appendix~\ref{app:fixed-confidence-upper}
    & --- \\
  Fixed-confidence gap lower bounds
    & ---
    & Appendix~\ref{app:fixed-confidence-lower} \\
  \bottomrule
\end{tabular}
\end{center}
Appendix~\ref{app:additional-fixed-budget} gives the empirical ES
guarantee for bounded contrasts, the independent lower bound
with known quantiles, and the fixed-budget extensions to $p=1$
and $K=2$.
Appendix~\ref{app:estimator-refinements} gives the estimator implementations.
Appendices~\ref{app:confirmatory-protocol}--\ref{app:evaluation-costs}
give the experimental protocols and key results. The supplement's
\texttt{docs/reproduction\_map.md} locates the complete grids, archived
figures, and source tables using the archived manuscript's numbering.
Appendix~\ref{app:spx-hedging} gives the SPX protocol and sensitivity checks.

\providecommand{\cF}{\mathcal{F}}
\providecommand{\cQ}{\mathcal{Q}}
\providecommand{\abs}[1]{\left\lvert #1\right\rvert}
\providecommand{\norm}[1]{\left\lVert #1\right\rVert}
\providecommand{\clip}[2]{\operatorname{clip}_{#1}\!\left(#2\right)}

\section{Formal Setup and Decision Criteria}
\label{app:formal-setup}

This appendix fixes notation used in the proofs and makes the adaptive
accounting convention precise.  The target, observation laws, and
fixed-budget risk are those in Section~\ref{sec:setup}.  Write
$\tau:=1-\alpha$ and $\kappa:=\min\{\alpha,\tau\}$.  For
$1<p<2$ and $2\le r\le\infty$, with $1/\infty:=0$, define
\begin{equation}
  a:=p\left(1-\frac1r\right),
  \qquad
  d:=p+2-\frac{2p}{r},
  \qquad
  \gamma:=\gamma(p,r)=\frac ad.
  \label{eq:adgamma}
\end{equation}
Then $0<\gamma<1/2$.

We use the class and notation of Section~\ref{sec:setup}; the definitions
below also allow $K\ge1$.  The fixed moment bounds imply
$\E\abs{L_j}^p\le\overline M$ by~\eqref{eq:derived-marginal-moment}.

For probability laws $P,Q$ on $\mathbb R$, let $\Gamma(P,Q)$ denote the set of
couplings with marginals $P$ and $Q$.  Define the extended transport costs
\[
\begin{aligned}
  \mathsf W_r^{\rm ext}(P,Q)
  &:=\inf_{\lambda\in\Gamma(P,Q)}
  \left(\int |x-y|^r\,\lambda(dx,dy)\right)^{1/r},
  &&2\le r<\infty,\\
  \mathsf W_\infty^{\rm ext}(P,Q)
  &:=\inf_{\lambda\in\Gamma(P,Q)}
  \operatorname*{ess\,sup}_{(x,y)\sim\lambda}|x-y|.
\end{aligned}
\]
The value may be infinite, allowing marginals without finite $r$th moments.

For a class $\cQ$ of joint laws, write
$\Pi_{\ind}(\cQ):=\{\bigotimes_{j=0}^K P_j:P\in\cQ\}$.

\begin{proposition}[Marginal form of the product class]
\label{prop:product-projection}
For every $K,p,r,M_0,B$,
\[
\Pi_{\ind}\!\left(\cP_{K,p,r}(M_0,B)\right)
=
\left\{
  \bigotimes_{j=0}^K P_j:
  \int |x|^p P_0(dx)\le M_0,\quad
  \max_{j\in[K]}\mathsf W_r^{\rm ext}(P_j,P_0)\le B
\right\}.
\]
\end{proposition}

\begin{proof}
Every admissible joint law supplies a coupling of $(P_0,P_j)$ with cost at most
$B$, proving one inclusion.  Conversely, let $F_{L_j}^{-1}$ be the lower
generalized quantile function associated with $P_j$, draw
$U\sim\operatorname{Unif}(0,1)$, and set $L_j=F_{L_j}^{-1}(U)$ for
$0\le j\le K$.

For $2\le r<\infty$ and $M>0$, define
$\clip{M}{x}:=\max\{-M,\min\{x,M\}\}$.  The standard one-dimensional
monotone rearrangement inequality
\citep[Theorem~2.9]{santambrogio2015optimal} gives, for every
$\lambda\in\Gamma(P_0,P_j)$,
\[
\begin{aligned}
&\int_0^1
 \left|
 \clip{M}{F_{L_j}^{-1}(u)}
 -\clip{M}{F_{L_0}^{-1}(u)}
 \right|^r\,du \\
&\qquad\le
 \int
 \left|
 \clip{M}{x}-\clip{M}{y}
 \right|^r\,\lambda(dx,dy)
 \le
 \int |x-y|^r\,\lambda(dx,dy).
\end{aligned}
\]
Fatou's lemma as $M\to\infty$ shows that the common quantile coupling has
cost no larger than any $\lambda$.  For $r=\infty$, fix
$\lambda\in\Gamma(P_0,P_j)$ with finite essential-supremum cost and let
$(X,Y)\sim\lambda$.  For every $2\le r'<\infty$, the finite-order result gives
\[
  \norm{F_{L_j}^{-1}(U)-F_{L_0}^{-1}(U)}_{L^{r'}}
  \le \norm{X-Y}_{L^{r'}}
  \le \norm{X-Y}_\infty.
\]
The left-hand side increases to
$\norm{F_{L_j}^{-1}(U)-F_{L_0}^{-1}(U)}_\infty$ as $r'\to\infty$.  Taking this
limit and then the infimum over such $\lambda$ proves optimality for the
essential-supremum cost.  Thus the common quantile coupling attains each
extended transport cost and satisfies all candidate--reference contrast
bounds, proving the reverse inclusion.
\end{proof}

Write $\cP:=\cP_{K,p,r}(M_0,B)$ for the fixed class.

\subsection{Counting Evaluations under Adaptive Sampling}

Throughout the fixed-confidence analysis, assume $K\ge2$.
At adaptive stage $t$, an algorithm chooses a nonempty candidate subset
$A_t\subseteq[K]$.  In the synchronized experiment, it evaluates the
reference and all candidates in $A_t$ on one common fresh random input.
In the independent experiment, it obtains fresh mutually independent
observations from the requested candidate arms and, when requested, the
reference.  We charge one unit for every arm--input evaluation.  A
synchronized round that evaluates the reference therefore costs $|A_t|+1$.
Let $N_j$ be the number of evaluations of candidate $j$ and let $N$ be the
total number of candidate and reference evaluations.  For an algorithm
$\mathcal A$, write $N_{\mathcal A}$ for this total cost under $\mathcal A$.

Following standard fixed-confidence terminology
\citep{kaufmann2016complexity}, a stopping algorithm is $\delta$-PAC on the
unique-best instances in $\cP$ if it stops almost surely on each such instance
and its output $\widehat j$ satisfies
\[
  \inf_{P\in\cP:\,|\mathcal J^\star(P)|=1}
  \Pp_P(\widehat j=j^\star(P))\ge1-\delta.
\]
For an observation model
$\mathsf e\in\{\mathrm{sync},\mathrm{ind}\}$ and a subclass
$\cQ\subseteq\cP$, let $\mathfrak A_{\mathsf e}(\delta;\cQ)$ be the
algorithms that are $\delta$-PAC on $\cQ$.  Their minimax expected
stopping cost is
\begin{equation}
  \mathfrak C_{\mathsf e}(\delta;\cQ)
  :=\inf_{\mathcal A\in\mathfrak A_{\mathsf e}(\delta;\cQ)}
  \sup_{P\in\cQ}\E_P N_{\mathcal A}.
  \label{eq:minimax-stopping-cost}
\end{equation}
For fixed $0<c_-\le c_+<\infty$ and $\Delta>0$, define
\begin{equation}
  \cQ_K^{\mathrm{eq}}(\Delta;c_-,c_+)
  :=\left\{
  P\in\cP_{K,p,r}(M_0,B):
  \begin{array}{l}
  |\mathcal J^\star(P)|=1,\\
  c_-\Delta\le\rho_j(P)-\rho_{j^\star(P)}(P)\le c_+\Delta\\
  \hfill\forall j\in[K]\setminus\{j^\star(P)\}
  \end{array}
  \right\}.
  \label{eq:equal-gap-band}
\end{equation}
We choose fixed constants $c_-,c_+$ so that the displayed hard families lie in
this band.

\section{Shared Technical Lemmas}
\label{app:preliminaries}

\subsection{Quantile Bounds and RU Objective Excess}

For a loss $Z$ with cumulative distribution function (CDF) $F_Z$, define
$q_\alpha(Z):=\inf\{t:F_Z(t)\ge\alpha\}$.
It satisfies
$F_Z(q_\alpha(Z)-)\le\alpha\le F_Z(q_\alpha(Z))$.  Since every arm has
$p$-th moment at most $\overline M$, its lower generalized quantile lies in
$[-Q_0,Q_0]$, where
\[
  Q_0:=\left(\frac{\overline M}{\kappa}\right)^{1/p},
  \qquad Q:=Q_0+1.
\]
Indeed, if $q_\alpha(Z)\ge0$, then
$\Pp(Z\ge q_\alpha(Z))\ge\tau$; if $q_\alpha(Z)<0$, then
$\Pp(Z\le q_\alpha(Z))\ge\alpha$.

Let $\ell(z,t):=t+(z-t)_+/\tau$ and $G_Z(t):=\E\ell(Z,t)$.  Given
$m$ observations from arm $j$, let $\widehat q_j$ be any measurable minimizer
of the empirical RU objective over $[-Q,Q]$; the smallest minimizer is a
canonical tie-break.

\begin{lemma}[Uniform RU objective excess]
\label{lem:ru-excess}
For $J\ge1$ arms, whose samples may be dependent across arms but are i.i.d.
within each arm, set $e_j:=G_{L_j}(\widehat q_j)-\ES_\alpha(L_j)\ge0$.
Then, for every $\delta\in(0,1)$,
\begin{equation}
  \Pp\left(
    \max_{1\le j\le J}e_j>
    \frac{2Q}{\tau}
    \sqrt{\frac{\log(2J/\delta)}{2m}}
  \right)\le\delta.
  \label{eq:ru-excess-highprob}
\end{equation}
Moreover, for a constant $C_{\mathrm{RU}}<\infty$ depending only on $\alpha$,
\begin{equation}
  \E\max_{1\le j\le J}e_j
  \le C_{\mathrm{RU}} Q
  \min\left\{1,\sqrt{\frac{\log(2J)}m}\right\}.
  \label{eq:ru-excess-expectation}
\end{equation}
\end{lemma}

\begin{proof}
Fix one arm and write $Z\sim P$, with CDF $F_Z$.
Let $P_m$, $\widehat F_m$, and $\widehat q$ denote its empirical
law, empirical CDF, and constrained empirical RU minimizer,
respectively.  For an integrable function $f$, write
$Pf:=\int f\,dP$ and $P_mf:=\int f\,dP_m$.
Put $h_t(z):=\ell(z,t)-\ell(z,0)$.
Subtracting the term independent of $t$ leaves the minimizers
unchanged and makes $h_t(z)$ uniformly bounded over
$|t|\le Q$ and $z\in\R$.  Then
\[
  h_t(z)=t-\frac1\tau\int_0^t\1_{\{z>u\}}\,du,
  \qquad
  \sup_{|t|\le Q}|(P_m-P)h_t|
  \le\frac Q\tau\|\widehat F_m-F_Z\|_\infty.
\]
The lower generalized $\alpha$-quantile minimizes the population RU objective
and lies in $[-Q,Q]$.  Empirical optimality therefore gives
\[
  0\le G_Z(\widehat q)-\ES_\alpha(Z)
  \le2\sup_{|t|\le Q}|(P_m-P)h_t|
  \le\frac{2Q}{\tau}\|\widehat F_m-F_Z\|_\infty.
\]
The Dvoretzky--Kiefer--Wolfowitz inequality with Massart's
sharp constant \citep{massart1990tight} and a union bound prove
\eqref{eq:ru-excess-highprob}.  Integrating the same bound, using
$\|\widehat F_m-F_Z\|_\infty\le1$, proves \eqref{eq:ru-excess-expectation}.
\end{proof}

\begin{lemma}[Dual representation of Expected Shortfall]
\label{lem:ES-dual}
For every integrable loss $Z$,
\[
  \ES_\alpha(Z)
  =\sup\{\E[WZ]:0\le W\le\tau^{-1}\ \text{almost surely},\ \E W=1\}.
\]
If $Z$ has a continuous law and $q$ is its unique $\alpha$-quantile, then
$W^\star=\tau^{-1}\1_{\{Z>q\}}$ is an optimizer.
\end{lemma}

\begin{proof}
For every feasible $W$ and $t\in\R$,
\[
  \E[WZ]=t+\E[W(Z-t)]
  \le t+\tau^{-1}\E[(Z-t)_+].
\]
Taking the infimum over $t$ gives the upper bound.  For the reverse
inequality, let $q$ be an $\alpha$-quantile, so
$\Pp(Z<q)\le\alpha\le\Pp(Z\le q)$, and put
\[
  p_{>}:=\Pp(Z>q),
  \qquad
  p_{=}:=\Pp(Z=q),
  \qquad
  \lambda_q:=
  \begin{cases}
    (\tau-p_{>})/p_{=},&p_{=}>0,\\
    0,&p_{=}=0.
  \end{cases}
\]
The quantile inequalities give $p_{>}\le\tau\le p_{>}+p_{=}$; when
$p_{=}=0$, they give $p_{>}=\tau$.  Hence $0\le\lambda_q\le1$ and
$\lambda_qp_{=}=\tau-p_{>}$.  Therefore
\[
  W^\star:=\tau^{-1}
  \left(\1_{\{Z>q\}}+\lambda_q\1_{\{Z=q\}}\right)
\]
is feasible, and
\[
  \E[W^\star Z]
  =\frac1\tau\E[Z\1_{\{Z>q\}}]
   +\frac q\tau(\tau-p_{>})
  =q+\frac1\tau\E[(Z-q)_+]
  =\ES_\alpha(Z),
\]
where the last equality uses that every $\alpha$-quantile minimizes the
RU objective.  Thus $W^\star$ attains the supremum.  For a continuous law,
$p_{=}=0$ and this reduces to $W^\star=\tau^{-1}\1_{\{Z>q\}}$.
\end{proof}

\begin{lemma}[ES continuity and bounds on simple regret]
\label{lem:ES-L1}
\label{lem:ES-diameter}
For integrable $X,Y$ on a common probability space,
\[
  \abs{\ES_\alpha(X)-\ES_\alpha(Y)}\le\tau^{-1}\E\abs{X-Y}.
\]
If $X-Y\in L^r$ for $2\le r\le\infty$, then
\[
  \abs{\ES_\alpha(X)-\ES_\alpha(Y)}
  \le\tau^{-1/r}\|X-Y\|_{L^r}.
\]
Consequently, on $\cP_{K,p,r}(M_0,B)$, every $j\in[K]$ satisfies
\[
  \abs{\theta_j(P)}\le B\tau^{-1/r},
  \qquad
  0\le\rho_{\widehat j}-\rho_\star\le2B\tau^{-1/r}.
\]
\end{lemma}

\begin{proof}
By Lemma~\ref{lem:ES-dual}, feasible weights satisfy
$0\le W\le\tau^{-1}$ and $\E W=1$.
The first bound follows from
$\abs{\E[W(X-Y)]}\le\tau^{-1}\E\abs{X-Y}$.
For $2\le r<\infty$, let $r'=r/(r-1)$. Then
\[
  \E W^{r'}\le\tau^{-(r'-1)},
  \qquad
  \|W\|_{L^{r'}}\le\tau^{-1/r}.
\]
H\"older's inequality proves the second bound; for $r=\infty$,
use $\E W=1$.
Taking suprema in both directions and applying the contrast
bound gives the stated bounds on relative ES and regret.
\end{proof}

\subsection{A Maximal Bernstein Inequality}

\begin{lemma}[Maximal Bernstein inequality]
\label{lem:max-bernstein}
Let $\cF$ be a sigma-field.  For $1\le j\le J$ and $1\le i\le m$,
suppose that, conditionally on $\cF$, the variables $X_{i,j}$ are
independent over $i$, centered, and satisfy
\[
  \E[X_{i,j}^2\mid\cF]\le v,
  \qquad
  \abs{X_{i,j}}\le h
  \quad\text{almost surely}.
\]
Dependence across $j$ is allowed.  Put
$\overline X_j=m^{-1}\sum_iX_{i,j}$.  Then there is a universal constant
$C<\infty$ such that, for every $\delta\in(0,1)$, conditionally on $\cF$,
\begin{align}
  \Pp\left(
  \max_{j\le J}\abs{\overline X_j}
  >\sqrt{\frac{2vs}{m}}+\frac{2hs}{3m}
  \,\middle|\,\cF\right)
  &\le\delta,
  \qquad s:=\log\frac{2J}{\delta},
  \label{eq:max-bern-hp}\\
  \E\left[\max_{j\le J}\abs{\overline X_j}\mid\cF\right]
  &\le C\left\{
  \sqrt{\frac{v\log(2J)}m}
  +\frac{h\log(2J)}m
  \right\}.
  \label{eq:max-bern-exp}
\end{align}
\end{lemma}

\begin{proof}
The conditional scalar Bernstein inequality and a union bound give
\eqref{eq:max-bern-hp}.  For the expectation, the Bernstein bound for
the moment generating function gives, for $0<\lambda<3/h$,
\[
  \E[e^{\lambda m\overline X_j}\mid\cF]
  \le\exp\left\{\frac{\lambda^2mv}{2(1-\lambda h/3)}\right\},
\]
and the same holds for $-\overline X_j$.  Applying log-sum-exp to the
$2J$ signed averages and choosing $\lambda$ of order
$\min\{\sqrt{\log(2J)/(mv)},1/h\}$ gives
\eqref{eq:max-bern-exp}.
\end{proof}

\section{Synchronized Fixed-Budget Upper Bound}
\label{app:sync-upper}

This section proves the synchronized upper bound in three steps: cross-fit
constrained empirical RU minimizers, establish a uniform conditional
second-moment bound for the observed candidate--reference score differences,
and apply maximal Bernstein concentration to their clipped averages.

Split the $n$ synchronized full-vector observations into a fitting fold
and an evaluation fold, each of size $m:=\lfloor n/2\rfloor$.
On the fitting fold, let $\widehat q_0,\ldots,\widehat q_K$ be measurably selected
constrained empirical RU minimizers.
Write $\widehat q=(\widehat q_0,\ldots,\widehat q_K)$ and let
$\cF_{\mathrm q}$ be the sigma-field generated by that fold.
On the evaluation fold, define
\begin{equation}
  D_{i,j}
  :=\ell(L_{i,j},\widehat q_j)
  -\ell(L_{i,0},\widehat q_0),
  \qquad j\in[K].
  \label{eq:sync-score}
\end{equation}
Unlike $D_j$ in~\eqref{eq:mechanism-sync-score},
$D_{i,j}$ uses fitted quantiles; its conditional mean need not
equal $\theta_j$.

\begin{lemma}[Conditional second-moment bound]
\label{lem:sync-score-moment}
There is a finite constant $V_{\mathrm{sync}}$, depending only on
$(\alpha,p,M_0,B)$, such that, conditionally on the fitting fold,
\[
  \max_{j\le K}\E[D_{i,j}^2\mid\cF_{\mathrm q}]
  \le V_{\mathrm{sync}}.
\]
\end{lemma}

\begin{proof}
For arbitrary $x,y,t,s$,
$\abs{(x-t)_+-(y-s)_+}\le\abs{x-y}+\abs{t-s}$.  Since every
constrained empirical RU minimizer lies in $[-Q,Q]$, we use
$\abs{\ell(x,t)-\ell(y,s)}\le\abs{x-y}/\tau+2Q(1+1/\tau)$
for $t,s\in[-Q,Q]$.
The contrast bound~\eqref{eq:contrast-moment} and $r\ge2$ imply
$\E\abs{L_j-L_0}^2\le B^2$.  Squaring the preceding display proves the
claim.
\end{proof}

For $H>0$, write $\clip{H}{x}:=\max\{-H,\min\{x,H\}\}$.  Both selectors break ties in favor of the smallest index.  For expected risk,
choose $s_{\mathrm{sync},K}:=\log(2K)$ and
$H_K:=\sqrt{V_{\mathrm{sync}}m/s_{\mathrm{sync},K}}$, and define
\begin{equation}
  \widehat\theta_j^{\mathrm{sync}}
  :=\frac1m\sum_{i=1}^m\clip{H_K}{D_{i,j}},
  \qquad
  \widehat j_{\mathrm{sync}}
  :=\min\operatorname*{arg\,min}_{j\in[K]}
  \widehat\theta_j^{\mathrm{sync}}.
  \label{eq:sync-estimator}
\end{equation}

\begin{theorem}[Synchronized uniform upper bound]
\label{thm:sync-upper}
There are constants $c,C<\infty$, depending only on the fixed class
constants, such that if $n\ge c\log(2K)$, then
\begin{equation}
  \sup_{P\in\cP_{K,p,r}}
  \E_P\max_{j\le K}
  \abs{\widehat\theta_j^{\mathrm{sync}}-\theta_j(P)}
  \le C\sqrt{\frac{\log(2K)}n}.
  \label{eq:sync-max-exp}
\end{equation}
Consequently,
\begin{equation}
  \mathfrak R_{\mathrm{sync}}(n,K;\cP_{K,p,r})
  \le C\sqrt{\frac{\log(2K)}n}.
  \label{eq:sync-risk-upper}
\end{equation}

For a prescribed error probability $\delta\in(0,1/2)$, replace
$s_{\mathrm{sync},K}$ by $s=\log(2K/\delta)$ and $H_K$ by
$\sqrt{V_{\mathrm{sync}}m/s}$.  If $n\ge cs$, then, for every
$P\in\cP_{K,p,r}$,
\begin{equation}
  \Pp_P\left(
  \max_{j\le K}\abs{\widehat\theta_j^{\mathrm{sync}}-\theta_j(P)}
  >C\sqrt{\frac sn}
  \right)\le\delta.
  \label{eq:sync-highprob}
\end{equation}
\end{theorem}

\begin{proof}
Condition on the fitting fold and put
$\mu_j(\widehat q):=\E[D_{i,j}\mid\cF_{\mathrm q}]
=G_{L_j}(\widehat q_j)-G_{L_0}(\widehat q_0)$.  By
Lemma~\ref{lem:sync-score-moment}, clipping contributes bias at most
$\E\!\left[
  |D_{i,j}|\1_{\{|D_{i,j}|>H\}}
  \,\middle|\,\cF_{\mathrm q}
\right]\le V_{\mathrm{sync}}/H$.
The centered clipped scores have conditional variance at most
$V_{\mathrm{sync}}$ and absolute value at most $2H$.  Combining the
clipping-bias bound with Lemma~\ref{lem:max-bernstein}, with $H=H_K$,
gives
\[
  \E\left[
  \max_{j\le K}
  \abs{\widehat\theta_j^{\mathrm{sync}}-\mu_j(\widehat q)}
  \,\middle|\,\cF_{\mathrm q}\right]
  \le C\sqrt{\frac{V_{\mathrm{sync}}\log(2K)}m}.
\]

For $0\le j\le K$, put
$e_j:=G_{L_j}(\widehat q_j)-\rho_j(P)$.  Since $e_j\ge0$,
\[
  \mu_j(\widehat q)-\theta_j(P)=e_j-e_0,
  \qquad
  \max_{j\le K}\abs{\mu_j(\widehat q)-\theta_j(P)}
  \le\max_{0\le k\le K}e_k.
\]
Lemma~\ref{lem:ru-excess} makes this term
$O(\{\log(2K)/m\}^{1/2})$ in expectation.  Combining the bounds proves
\eqref{eq:sync-max-exp}.

For the selector, choose any $j^\circ\in\mathcal J^\star(P)$.  Deterministically,
$\rho_{\widehat j_{\mathrm{sync}}}-\rho_\star
=\theta_{\widehat j_{\mathrm{sync}}}-\theta_{j^\circ}
\le2\max_{j\le K}\abs{\widehat\theta_j^{\mathrm{sync}}-\theta_j}$,
which proves \eqref{eq:sync-risk-upper}.  For
\eqref{eq:sync-highprob}, use Lemma~\ref{lem:ru-excess} with failure
probability $\delta/2$, the clipping-bias bound
$V_{\mathrm{sync}}/H$, and \eqref{eq:max-bern-hp} with failure
probability $\delta/2$.  Together these terms are bounded by
$C(s/m)^{1/2}$.
\end{proof}

\begin{remark}[Why the proof uses clipped scores]
A median-of-means estimator gives the same prescribed-confidence bound
\citep{bubeck2013heavy}.
For expected simple regret without an additional $\log n$ factor,
clipped scores are convenient because the clipping bias and the maximal
Bernstein fluctuation are both controlled directly at
$s_{\mathrm{sync},K}=\log(2K)$.
\end{remark}

\section{Independent Fixed-Budget Upper Bound}
\label{app:ind-upper}

This section proves the independent upper bound by decomposing the error
into relative winsorization bias, stochastic fluctuation, and RU objective
excess.  The marginal winsorization step follows standard heavy-tail arguments
\citep{bubeck2013heavy}; the contrast moment bound controls the relative bias,
whose balance with stochastic error yields the exponent $\gamma(p,r)$.

For $T>0$, define upper winsorization by
$w_T(z):=z\wedge T=\min\{z,T\}$.
Split every arm's independent sample into a fitting fold and an
evaluation fold of size $m=\lfloor n/2\rfloor$.  Let $\widehat q_j$ be a
measurably selected constrained empirical RU minimizer on the first fold, and let
$\cF_{\mathrm q}$ be the
sigma-field generated by all fitting folds.  On the evaluation fold, set
\[
  U_{i,j}^{(T)}:=\ell(w_T(L_{i,j}),\widehat q_j),
  \qquad
  \widehat G_j^{(T)}:=\frac1m\sum_{i=1}^mU_{i,j}^{(T)},
\]
and define
\begin{equation}
  \widehat\theta_j^{\mathrm{ind},T}
  :=\widehat G_j^{(T)}-\widehat G_0^{(T)},
  \qquad
  \widehat j_{\mathrm{ind}}
  :=\min\operatorname*{arg\,min}_{j\in[K]}
  \widehat\theta_j^{\mathrm{ind},T}.
  \label{eq:ind-estimator}
\end{equation}

\begin{lemma}[Winsorized score variance and range]
\label{lem:ind-score}
There are constants $C_V,C_R<\infty$, depending only on the fixed class
constants, such that for every $T\ge2Q+1$, conditionally on the quantile
fold,
\begin{align}
  \max_{0\le j\le K}
  \Var(U_{i,j}^{(T)}\mid\cF_{\mathrm q})
  &\le C_VT^{2-p},
  \label{eq:ind-var}\\
  \max_{0\le j\le K}
  \abs{U_{i,j}^{(T)}-
  \E[U_{i,j}^{(T)}\mid\cF_{\mathrm q}]}
  &\le C_RT.
  \label{eq:ind-range}
\end{align}
\end{lemma}

\begin{proof}
Since $|\widehat q_j|\le Q$,
$|U_{i,j}^{(T)}|\le Q+\tau^{-1}\{Q+\min\{(L_{i,j})_+,T\}\}$.
For $T\ge2Q+1$ this is at most $(1+2/\tau)T$.
Subtracting the conditional mean at most doubles this bound.

For $x\ge0$, $\min\{x,T\}^2\le T^{2-p}x^p$.
The evaluation fold is independent of the fitting fold, so
$\E[(U_{i,j}^{(T)})^2\mid\cF_{\mathrm q}]
\le C(Q^2+\overline M T^{2-p})$ for a constant $C$ depending
only on $\alpha$. Since $T\ge1$, this gives the variance bound.
\end{proof}

\begin{lemma}[Uniform relative winsorization bias]
\label{lem:ind-bias}
There is a constant $C_b<\infty$ such that, uniformly over
$P\in\cP_{K,p,r}$, for every $T\ge2Q+1$ and $j\in[K]$,
\begin{equation}
  \abs{\theta_j(P)-
  [\ES_\alpha(w_T(L_j))-\ES_\alpha(w_T(L_0))]}
  \le C_bT^{-a}.
  \label{eq:ind-bias-bound}
\end{equation}
\end{lemma}

\begin{proof}
Since $T$ exceeds both relevant quantiles,
$\ES_\alpha(Z)-\ES_\alpha(w_T(Z))=\tau^{-1}\E[(Z-T)_+]$.
Under the coupling specified by $P$, let
$A_T=\{\max(L_j,L_0)>T\}$.  Then
$\abs{(L_j-T)_+-(L_0-T)_+}\le\abs{L_j-L_0}\1_{A_T}$.
For finite $r$, H\"older's inequality and Markov's inequality give
\[
  \E\!\left[|L_j-L_0|\1_{A_T}\right]
  \le B\Pp(A_T)^{1-1/r}
  \le B(2\overline M T^{-p})^{1-1/r}.
\]
For $r=\infty$, the same argument gives
$\E\!\left[|L_j-L_0|\1_{A_T}\right]\le B\Pp(A_T)$.
Division by $\tau$ proves the claim.
\end{proof}

For expected risk, let $s_{\mathrm{ind},K}:=\log(2(K+1))$ and
$T_K:=2Q+1+(m/s_{\mathrm{ind},K})^{1/d}$.

\begin{theorem}[Independent uniform upper bound]
\label{thm:ind-upper}
There are constants $c,C<\infty$, depending only on the fixed class
constants, such that if $n\ge c\log(2K)$, then the estimator
\eqref{eq:ind-estimator} with $T=T_K$ satisfies
\begin{equation}
  \sup_{P\in\cP_{K,p,r}}
  \E_P\max_{j\le K}
  \abs{\widehat\theta_j^{\mathrm{ind},T_K}-\theta_j(P)}
  \le C\left(\frac{\log(2K)}n\right)^\gamma.
  \label{eq:ind-max-exp}
\end{equation}
Consequently,
\begin{equation}
  \mathfrak R_{\mathrm{ind}}(n,K;\cP_{K,p,r})
  \le C\left(\frac{\log(2K)}n\right)^\gamma.
  \label{eq:ind-risk-upper}
\end{equation}

For prescribed $\delta\in(0,1/2)$, put
$s=\log(2(K+1)/\delta)$ and $T_{K,\delta}:=2Q+1+(m/s)^{1/d}$.
If $n\ge cs$, then, for every $P\in\cP_{K,p,r}$,
\begin{equation}
  \Pp_P\left(
  \max_{j\le K}
  \abs{\widehat\theta_j^{\mathrm{ind},T_{K,\delta}}-\theta_j(P)}
  >C\left(\frac sn\right)^\gamma
  \right)\le\delta.
  \label{eq:ind-highprob}
\end{equation}
\end{theorem}

\begin{proof}
Condition on the fitting folds and let
$\mu_j^{(T)}(\widehat q_j)
:=\E[U_{i,j}^{(T)}\mid\cF_{\mathrm q}]$.
Lemmas~\ref{lem:ind-score} and~\ref{lem:max-bernstein}, applied to the
$K+1$ arm averages, give
\[
  \E\!\left[
  \max_{0\le j\le K}
  \abs{\widehat G_j^{(T)}-\mu_j^{(T)}(\widehat q_j)}
  \,\middle|\,\cF_{\mathrm q}
  \right]
  \le C\left\{
  T^{1-p/2}\sqrt{\frac{\log(2K)}m}
  +T\frac{\log(2K)}m
  \right\}.
\]
The same bound holds after taking expectations over the fitting data.
For every $t\le T$,
\begin{equation}
  G_L(t)-G_{w_T(L)}(t)
  =\frac1\tau\E[(L-T)_+].
  \label{eq:winsorized-objective-shift}
\end{equation}
Because $T>Q$, the raw and winsorized objectives differ by this constant
throughout the optimization interval, and their lower generalized quantiles
coincide in $[-Q_0,Q_0]$.  Hence
\[
  G_{w_T(L_j)}(\widehat q_j)-\ES_\alpha(w_T(L_j))
  =G_{L_j}(\widehat q_j)-\ES_\alpha(L_j)=:e_j.
\]
Lemma~\ref{lem:ru-excess} bounds the maximal objective excess by
$C\{\log(2K)/m\}^{1/2}$ in expectation.  Since $e_j,e_0\ge0$,
$|e_j-e_0|\le\max\{e_j,e_0\}$.  Lemma~\ref{lem:ind-bias} adds $CT^{-a}$.  Thus
\begin{equation}
  \E\max_{j\le K}
  \abs{\widehat\theta_j^{\mathrm{ind},T}-\theta_j}
  \le C\left\{
  T^{-a}
  +T^{1-p/2}\sqrt{\frac{s_{\mathrm{ind},K}}m}
  +T\frac{s_{\mathrm{ind},K}}m
  +\sqrt{\frac{s_{\mathrm{ind},K}}m}
  \right\}.
  \label{eq:ind-master}
\end{equation}

Put $x=s_{\mathrm{ind},K}/m$ and $T\asymp x^{-1/d}$.  The first two
terms are of order $x^\gamma$:
\[
  T^{-a}\asymp x^{a/d}=x^\gamma,
  \qquad
  T^{1-p/2}x^{1/2}
  \asymp x^{1/2-(1-p/2)/d}=x^\gamma.
\]
Moreover, $1-1/d-\gamma=(1-p/r)/d>0$, so
$Tx\asymp x^{1-1/d}=o(x^\gamma)$ as $x\downarrow0$, and
$x^{1/2}\le x^\gamma$ for $0<x\le1$ because $\gamma<1/2$.  This proves
\eqref{eq:ind-max-exp}.  The simple-regret result follows from the same
deterministic selection inequality as in Theorem~\ref{thm:sync-upper}.

For \eqref{eq:ind-highprob}, combine Lemma~\ref{lem:ru-excess}, the
union Bernstein bound \eqref{eq:max-bern-hp}, and
Lemma~\ref{lem:ind-bias} with $T=T_{K,\delta}$.  The same exponent
calculation completes the proof.
\end{proof}

\section{Matching Fixed-Budget Lower Bounds on a Common Class}
\label{app:fixed-budget-lower}

We construct two families, each with $K$ hypotheses, in a single
class with moment bounds independent of $K$.
The independent family concentrates the decision-relevant change in a
remote component, while the synchronized family uses bounded contrasts with
a nonvanishing residual-noise scale.

\subsection{Information Lemmas}

\begin{lemma}[Fano bound]
\label{lb:lem:fano}
Let $K\ge2$, let $V$ be uniform on $[K]$, and let the observation
$Z$ have law $Q_v$ conditional on $V=v$.
If there is a law $\bar Q$ such that
\[
  \frac1K\sum_{v=1}^K\KL(Q_v\|\bar Q)\le\frac18\log K,
\]
then every estimator $\widehat V$ satisfies
\[
  \sup_{v\in[K]}Q_v(\widehat V\ne v)
  \ge1-\frac18-\frac{\log2}{\log K}.
\]
The right-hand side is at least $1/2$ for $K\ge8$.
\end{lemma}

\begin{proof}
The information-radius identity bounds the mutual information $I(V;Z)$ by
$K^{-1}\sum_v\KL(Q_v\|\bar Q)$.  Fano's inequality
\citep{scarlett2019introductory} gives the stated average-error bound,
and maximum error is no smaller than average error.
\end{proof}

\subsection{Independent Evaluation: A Remote-Tail Family}

Let $\Phi$ denote the standard normal CDF.
Let $s_{\mathrm{tail}}\ge1$ be the scale introduced in
Section~\ref{sec:mechanism}.  Put
\[
  A:=4s_{\mathrm{tail}},
  \qquad
  \pi:=s_{\mathrm{tail}}^{-p},
  \qquad
  b:=
  \begin{cases}
    s_{\mathrm{tail}}^{p/r},&r<\infty,\\
    1,&r=\infty.
  \end{cases}
\]
Let $G_{\mathrm{cen}}:=\mathsf N(0,1)$ and
$G_{\mu,s_{\mathrm{tail}}}:=\mathsf N(\mu,s_{\mathrm{tail}}^2)$
for $\mu\in\R$, and define
\begin{equation}
  F_0:=(1-\pi)G_{\mathrm{cen}}+\pi G_{A,s_{\mathrm{tail}}},
  \qquad
  F_1:=(1-\pi)G_{\mathrm{cen}}+\pi G_{A-b,s_{\mathrm{tail}}}.
  \label{lb:eq:F01}
\end{equation}
We call the components centered at $A$ and $A-b$ remote.
We choose the mass $\pi$ so that $\pi s_{\mathrm{tail}}^p=1$
and the shift $b$ so that $\pi^{1/r}b=1$. Since $r>p$, the standardized shift
$b/s_{\mathrm{tail}}$ tends to zero. Yet both remote means grow
like $4s_{\mathrm{tail}}$, while the mixture quantiles remain
bounded, as the next lemma shows.
For a distribution $F$, write $\ES_\alpha(F):=\ES_\alpha(Z)$ for $Z\sim F$.

\begin{lemma}[Uniform class membership]
\label{lb:lem:remote-membership}
There exist constants $M_{0,{\rm rem}},Q_{\rm rem}$ and
$s_{\mathrm{tail},0}<\infty$, depending only on $(\alpha,p,r)$, such that
for every $s_{\mathrm{tail}}\ge s_{\mathrm{tail},0}$:
\begin{enumerate}[label=(\roman*)]
  \item both $F_0$ and $F_1$ have $p$th moment at most $M_{0,{\rm rem}}$;
  \item their lower generalized $\alpha$-quantiles lie in
  $[-Q_{\rm rem},Q_{\rm rem}]$;
  \item under the coupling that shares the mixture label and Gaussian
  draw, let $Z_i\sim F_i$ denote the coupled variables.  Their displacement
  is $b$ on the remote event and zero otherwise, so
  $\E|Z_1-Z_0|^r=\pi b^r=1$ for finite $r$, while
  $\abs{Z_1-Z_0}\le1$ for $r=\infty$.
\end{enumerate}
All constants are independent of $K$.
\end{lemma}

\begin{proof}
Since $b\le s_{\mathrm{tail}}$ for $s_{\mathrm{tail}}\ge1$, there is a constant $C_p<\infty$, depending only
on $p$, such that
\[
  \E_{G_{A-t,s_{\mathrm{tail}}}}\abs Z^p
  =s_{\mathrm{tail}}^p\E\abs{4-t/s_{\mathrm{tail}}+W}^p
  \le C_ps_{\mathrm{tail}}^p,
  \qquad0\le t\le b,
\]
where $W\sim\mathsf N(0,1)$.  Multiplication by
$\pi=s_{\mathrm{tail}}^{-p}$ gives a uniform marginal $p$-moment bound.

The moment bound places both lower generalized $\alpha$-quantiles in a fixed
interval $[-Q_{\rm rem},Q_{\rm rem}]$.

For the coupling, draw $I_{\mathrm{rem}}\sim\operatorname{Bernoulli}(\pi)$.
If $I_{\mathrm{rem}}=0$, use the same $G_{\mathrm{cen}}$ draw.  If $I_{\mathrm{rem}}=1$, draw one
$W\sim\mathsf N(0,1)$ and set $Z_0=A+s_{\mathrm{tail}}W$ and $Z_1=A-b+s_{\mathrm{tail}}W$.
The contrast identities follow immediately.
\end{proof}

\begin{lemma}[Finite KL at the remote-tail scale]
\label{lb:lem:remote-kl}
For every $s_{\mathrm{tail}}\ge1$,
\[
  \KL(F_1\|F_0)
  \le\frac{\pi b^2}{2s_{\mathrm{tail}}^2}
  =\frac12s_{\mathrm{tail}}^{-d}.
\]
\end{lemma}

\begin{proof}
Revealing the mixture label gives KL divergence
$\pi b^2/(2s_{\mathrm{tail}}^2)$ by the equal-variance Gaussian formula.
Marginalization cannot increase KL, and substituting $\pi$ and $b$
gives $s_{\mathrm{tail}}^{-d}/2$.
\end{proof}

\begin{lemma}[Expected-Shortfall separation]
\label{lb:lem:remote-es}
There are constants $0<c_{\mathrm{ES}}\le C_{\mathrm{ES}}<\infty$ and
$s_{\mathrm{tail},1}\ge s_{\mathrm{tail},0}$, depending only on
$(\alpha,p,r)$, such that for all $s_{\mathrm{tail}}\ge s_{\mathrm{tail},1}$,
\[
  c_{\mathrm{ES}}\pi b
  \le\ES_\alpha(F_0)-\ES_\alpha(F_1)
  \le C_{\mathrm{ES}}\pi b.
\]
Thus the separation has order $s_{\mathrm{tail}}^{-a}$.
\end{lemma}

\begin{proof}
Use the coupling from Lemma~\ref{lb:lem:remote-membership} and write
$Z_0=Z_1+bI_{\mathrm{rem}}$.  Let $q_1$ be the $\alpha$-quantile of $Z_1$.  By
Lemma~\ref{lem:ES-dual},
$W_1=\tau^{-1}\1_{\{Z_1>q_1\}}$ is a dual optimizer.  Hence
\[
  \ES_\alpha(Z_0)-\ES_\alpha(Z_1)
  \ge\E[W_1(Z_0-Z_1)]
  =\frac{\pi b}{\tau}\Pp(A-b+s_{\mathrm{tail}}W>q_1).
\]
For all sufficiently large $s_{\mathrm{tail}}$,
$q_1\le Q_{\rm rem}\le s_{\mathrm{tail}}$ and $b\le s_{\mathrm{tail}}$, so
$(q_1-A+b)/s_{\mathrm{tail}}\le-2$ and the conditional exceedance
probability is at least $\Phi(2)$.
For the upper bound, let $W_0$ be the dual optimizer for $Z_0$. Then
\[
  \ES_\alpha(Z_0)-\ES_\alpha(Z_1)
  \le\E[W_0(Z_0-Z_1)]\le\frac{\pi b}{\tau}.
\]
Finally, $\pi b=s_{\mathrm{tail}}^{-p(1-1/r)}=s_{\mathrm{tail}}^{-a}$, including the convention
$r=\infty$.
\end{proof}

For each $v\in[K]$, define a joint law $P_v^{\mathrm{rem}}$ as follows.  Draw
$I_{\mathrm{rem}}\sim\operatorname{Bernoulli}(\pi)$.  If
$I_{\mathrm{rem}}=0$, draw $C\sim G_{\mathrm{cen}}$ and set all $K+1$ losses equal to $C$.
If $I_{\mathrm{rem}}=1$, draw
$W\sim\mathsf N(0,1)$ and set
\[
  L_0=A+s_{\mathrm{tail}}W,
  \qquad
  L_v=A-b+s_{\mathrm{tail}}W,
  \qquad
  L_j=A+s_{\mathrm{tail}}W\quad(j\ne v).
\]
Thus arm $v$ has marginal $F_1$ and every other candidate has marginal
$F_0$.

\begin{theorem}[Independent $K$-arm Fano lower bound]
\label{lb:thm:ind-fano}
There are constants $c,c_0>0$,
depending only on $(\alpha,p,r)$, such that for every $K\ge8$ and
$n\ge c_0\log K$,
\[
  \mathfrak R_{\mathrm{ind}}\!\left(
  n,K;
  \cP_{K,p,r}(M_{0,{\rm rem}},1)
  \right)
  \ge c\left(\frac{\log K}{n}\right)^\gamma.
\]
\end{theorem}

\begin{proof}
Lemma~\ref{lb:lem:remote-membership} and the construction above place the
entire hard family in the displayed class with constants independent of
$K$, $n$, and $v$: non-special contrasts vanish, while the special contrast
has $r$th moment one for finite $r$ and essential supremum one for
$r=\infty$.
Let $Q_v^{\mathrm{rem}}$ be the independent observation law under
$P_v^{\mathrm{rem}}$, and let
$\bar Q^{\mathrm{rem}}:=\bigotimes_{j=0}^K F_0^{\otimes n}$.
Only arm $v$ differs, so Lemma~\ref{lb:lem:remote-kl} gives
\[
  \KL(Q_v^{\mathrm{rem}}\|\bar Q^{\mathrm{rem}})
  =n\KL(F_1\|F_0)\le\frac n2s_{\mathrm{tail}}^{-d}.
\]
Choose $s_{\mathrm{tail}}=(4n/\log K)^{1/d}$.  For $n\ge c_0\log K$, this is at least
$s_{\mathrm{tail},1}$ and the average KL is at most $(1/8)\log K$.
Lemma~\ref{lb:lem:fano} implies that every selector errs with probability
at least $1/2$ for some $v$.  Under $P_v^{\mathrm{rem}}$, arm $v$ is uniquely best and
every incorrect arm has gap
\[
  \Delta_{\mathrm{tail}}
  :=\ES_\alpha(F_0)-\ES_\alpha(F_1)
  \ge c_{\mathrm{ES}}s_{\mathrm{tail}}^{-a}
  =c_{\mathrm{ES}}4^{-\gamma}
  \left(\frac{\log K}{n}\right)^\gamma.
\]
Taking the supremum over the hard family and then the infimum over
selectors gives the result.
For each fixed $(n,K)$, the reference marginal $F_0$ is the same under
every hypothesis and the comparison law.  Revealing it leaves the KL
comparison, and hence the Fano lower bound, unchanged.
\end{proof}

\begin{corollary}[The remote family under both experiments]
\label{cor:remote-matched}
Let $s_{\mathrm{tail}}=(4n/\log K)^{1/d}$ and
$\mathcal H_{n,K}^{\rm rem}:=\{P_v^{\rm rem}:v\in[K]\}$ denote the remote-tail
family at this scale.  Write $\pi=s_{\mathrm{tail}}^{-p}$ and
$\Delta_{\mathrm{tail}}:=\ES_\alpha(F_0)-\ES_\alpha(F_1)$.  Under the conditions of
Theorem~\ref{lb:thm:ind-fano},
\[
\begin{aligned}
  \mathfrak R_{\ind}(n,K;\mathcal H_{n,K}^{\rm rem})
  &\ge \frac12\Delta_{\mathrm{tail}}
  \ge \frac{c_{\mathrm{ES}}}{2}4^{-\gamma}
  \left(\frac{\log K}{n}\right)^\gamma,\\
  \mathfrak R_{\sync}(n,K;\mathcal H_{n,K}^{\rm rem})
  &=\left(1-\frac1K\right)\Delta_{\mathrm{tail}}(1-\pi)^n.
\end{aligned}
\]
This compares the two observation experiments on the same family of joint
distributions.
\end{corollary}

\begin{proof}
The independent lower bound follows from the Fano argument in
Theorem~\ref{lb:thm:ind-fano}, restricted to its hard family.  Let
$E_{\rm nr}$ be the event that no synchronized observation comes from the remote component.
On $E_{\rm nr}^c$, any observation from the remote component identifies the special arm $v$ exactly.
Conditional on $E_{\rm nr}$, the observation law is identical for every
$v\in[K]$.

For any possibly randomized selector, let
$a_j:=\Pp(\widehat j=j\mid E_{\rm nr})$.  Since $\sum_{j=1}^K a_j=1$,
\[
  \sup_{v\in[K]}
  \Pp_{P_v^{\rm rem}}(\widehat j\ne v\mid E_{\rm nr})
  =1-\min_{v\in[K]}a_v
  \ge1-\frac1K.
\]
Selecting uniformly on $E_{\rm nr}$ and selecting the revealed arm on
$E_{\rm nr}^c$ attains equality.  Since every incorrect selection has regret
$\Delta_{\mathrm{tail}}$ and $\Pp(E_{\rm nr})=(1-\pi)^n$, the synchronized identity follows.
\end{proof}

\begin{remark}[A family without a uniform variance bound]
Each fixed Gaussian mixture has a finite second moment, but the sequence has no
uniform second-moment bound: the remote component contributes
$\pi s_{\mathrm{tail}}^2=s_{\mathrm{tail}}^{2-p}\to\infty$.  Thus the sequence satisfies uniform reference
$p$th-moment and contrast-moment bounds without a uniform variance bound.
\end{remark}

\subsection{Synchronized Evaluation: A Noisy-Contrast Family}

In the family of Corollary~\ref{cor:remote-matched}, a single
shared observation from the remote component identifies the best
candidate. With a common loss and deterministic shifts, every
shared observation would reveal all pairwise differences.
We therefore make the contrasts random.

Let $C\sim\mathsf N(0,1)$ be the common loss and fix
$0<\sigma\le\sigma_{\max}<\infty$. For $\zeta\in(0,1)$,
let $Z_\zeta\in\{-1,1\}$ be independent of $C$ with
$\Pp(Z_\zeta=1)=\zeta$. To see how the sign probability affects
tail risk, define $\Psi_\sigma(\zeta):=\ES_\alpha(C+\sigma Z_\zeta)$.

\begin{lemma}[ES differences under Bernoulli perturbations]
\label{lb:lem:bernoulli-es}
Fix $\sigma_{\max}<\infty$.  There are constants
$0<c_\alpha\le C_\alpha<\infty$, depending only on
$(\alpha,\sigma_{\max})$, such that for every
$0<\sigma\le\sigma_{\max}$ and $\zeta,\zeta'\in[1/4,1/2]$,
\[
  c_\alpha\sigma\abs{\zeta-\zeta'}
  \le\abs{\Psi_\sigma(\zeta)-\Psi_\sigma(\zeta')}
  \le C_\alpha\sigma\abs{\zeta-\zeta'}.
\]
Moreover, $\Psi_\sigma$ is strictly increasing.
\end{lemma}

\begin{proof}
For $t\in\R$, define
\[
  G(\zeta,t)
  :=t+\frac1\tau\left\{
  (1-\zeta)\E(C-\sigma-t)_+
  +\zeta\E(C+\sigma-t)_+
  \right\}.
\]
The loss distribution has an everywhere positive density, so
$G(\zeta,\cdot)$ has a unique minimizer $t_\zeta$.  Define
\[
  h_\sigma(t):=\frac1\tau\left\{
  \E(C+\sigma-t)_+-\E(C-\sigma-t)_+
  \right\}.
\]
For $\zeta>\zeta'$, optimality of $t_\zeta$ and $t_{\zeta'}$ gives the
two-sided inequality
\[
  (\zeta-\zeta')h_\sigma(t_\zeta)
  \le \Psi_\sigma(\zeta)-\Psi_\sigma(\zeta')
  \le(\zeta-\zeta')h_\sigma(t_{\zeta'}).
\]
The almost-sure bounds
$C-\sigma_{\max}\le C+\sigma Z_\zeta\le C+\sigma_{\max}$ imply that all
$t_\zeta$, $\zeta\in[1/4,1/2]$, lie in
$[-Q_{\mathrm{sync}},Q_{\mathrm{sync}}]$ for a finite $Q_{\mathrm{sync}}$ depending only on
$(\alpha,\sigma_{\max})$.  By Fubini,
\[
  \E(C+\sigma-t)_+-\E(C-\sigma-t)_+
  =\int_{-\sigma}^{\sigma}\Pp(C>t-u)\,du.
\]
For $t\in[-Q_{\mathrm{sync}},Q_{\mathrm{sync}}]$ and $|u|\le\sigma_{\max}$, the
integrand is at least
$\Pp(C>Q_{\mathrm{sync}}+\sigma_{\max})>0$ and at most one.  Hence, uniformly over
these minimizers,
\[
  \frac{2\sigma}{\tau}\Pp(C>Q_{\mathrm{sync}}+\sigma_{\max})
  \le h_\sigma(t_\zeta)\le\frac{2\sigma}{\tau}.
\]
Substitution into this inequality proves the two-sided bound and strict
monotonicity; exchanging $\zeta$ and $\zeta'$ gives the absolute-value form.
\end{proof}

Fix $\zeta_0=1/2$ and $\delta_0\in(0,1/4]$.
For each hypothesis $v\in[K]$, define the joint law
$P_v^{\mathrm{sync}}$ by drawing $C\sim\mathsf N(0,1)$ and,
independently of $C$, mutually independent signs
$Z_1,\ldots,Z_K\in\{-1,1\}$ with
\[
  \zeta_{v,j}:=\zeta_0-\delta_0\1_{\{j=v\}},
  \qquad
  \Pp(Z_j=1)=\zeta_{v,j}.
\]
Set
\begin{equation}
  L_0=C,
  \qquad
  L_j=C+\sigma Z_j,
  \quad j\in[K].
  \label{lb:eq:sync-family}
\end{equation}

\begin{proposition}[Uniform class membership]
\label{lb:prop:sync-membership}
For fixed $\sigma_{\max}$ there is a constant $M_{0,\mathrm{sync}}<\infty$,
independent of $K$, $v$, and $\delta_0$, such that the family
\eqref{lb:eq:sync-family}, with
$0<\sigma\le\sigma_{\max}$ and $0<\delta_0\le1/4$, belongs to
$\cP_{K,p,r}(M_{0,\mathrm{sync}},\sigma_{\max})$ for every $2\le r\le\infty$.
\end{proposition}

\begin{proof}
The reference is standard normal, so its $p$th moment is a fixed constant.
The contrasts equal $\sigma Z_j$, hence are bounded by $\sigma$.  Since
$\zeta_{v,j}\in[1/4,1/2]$, their variances are at least $3\sigma^2/4$, so the
residual noise does not degenerate.
\end{proof}

For $u,v\in[0,1]$, let
$\operatorname{kl}(u,v):=
\KL(\operatorname{Bernoulli}(u)\|
     \operatorname{Bernoulli}(v))$
denote binary relative entropy, allowing the value $+\infty$.
For $u,v\in(0,1)$, this equals
$u\log(u/v)+(1-u)\log\{(1-u)/(1-v)\}$.

\begin{lemma}[Synchronized KL bound]
\label{lb:lem:sync-kl}
Let $P_\circ^{\mathrm{sync}}$ be the law obtained from the preceding
construction by setting $\delta_0=0$, with the law of $C$
and all independence assumptions unchanged. Then
\[
  \KL(P_v^{\mathrm{sync}}\|P_\circ^{\mathrm{sync}})
  \le\operatorname{kl}(\zeta_0-\delta_0,\zeta_0)
  \le4\delta_0^2.
\]
\end{lemma}

\begin{proof}
In the joint law of $(C,Z_1,\ldots,Z_K)$, only the distribution
of $Z_v$ changes. The loss vector is a measurable function of
$(C,Z_1,\ldots,Z_K)$, so data
processing gives the first inequality.  The second follows from the
chi-squared divergence bound $\KL(P\|Q)\le\chi^2(P\|Q)$ and
\[
  \chi^2(\operatorname{Bernoulli}(1/2-\delta_0)
  \|\operatorname{Bernoulli}(1/2))=4\delta_0^2.
\]
\end{proof}

\begin{theorem}[Synchronized $K$-arm lower bound]
\label{lb:thm:sync-fano}
There are constants $c,c_0>0$,
depending only on $(\alpha,p,r,\sigma_{\max})$, such that for every
$K\ge8$, $n\ge c_0\log K$, and
$0<\sigma\le\sigma_{\max}$,
\[
  \mathfrak R_{\mathrm{sync}}\!\left(
  n,K;
  \cP_{K,p,r}(M_{0,\mathrm{sync}},\sigma_{\max})
  \right)
  \ge c\sigma\sqrt{\frac{\log K}{n}}.
\]
\end{theorem}

\begin{proof}
Let $Q_v^{\mathrm{sync}}=(P_v^{\mathrm{sync}})^{\otimes n}$ and
$\bar Q^{\mathrm{sync}}=(P_\circ^{\mathrm{sync}})^{\otimes n}$.  By
Lemma~\ref{lb:lem:sync-kl},
$\KL(Q_v^{\mathrm{sync}}\|\bar Q^{\mathrm{sync}})\le4n\delta_0^2$.  Choose
$\delta_0:=\sqrt{\log K/(32n)}$.
For $n\ge c_0\log K$, this is at most $1/4$, and the average KL is at
most $(1/8)\log K$.  Fano's inequality gives an error probability of at
least $1/2$ for some hypothesis.  By
Lemma~\ref{lb:lem:bernoulli-es}, arm $v$ is uniquely best and every
other arm has gap
\[
  \Psi_\sigma(\zeta_0)-\Psi_\sigma(\zeta_0-\delta_0)
  \ge c_\alpha\sigma\delta_0.
\]
Proposition~\ref{lb:prop:sync-membership} places the family in the displayed
fixed class, completing the minimax lower bound.
\end{proof}

\paragraph{Completion of Theorem~\ref{thm:main-fixed-budget}.}
Set $\sigma_{\max}=1$ and define
$M_{0,\star}:=\max\{M_{0,{\rm rem}},M_{0,\mathrm{sync}}\}$.
Lemma~\ref{lb:lem:remote-membership} and
Proposition~\ref{lb:prop:sync-membership} place both lower-bound families
in $\cP_{K,p,r}(M_{0,\star},1)$, with constants independent of $K$ and $n$.
For the prescribed $M_0,B>0$, define
\[
  s:=\min\left\{1,
    \left(\frac{M_0}{M_{0,\star}}\right)^{1/p},
    B\right\}>0.
\]
Scaling every loss by $s$ maps the common class into
$\cP_{K,p,r}(M_0,B)$: the reference moment is at most
$s^pM_{0,\star}\le M_0$, and each contrast norm is at most
$s\le B$, including when $r=\infty$.

In either experiment, this invertible transformation gives a bijection
between measurable selectors before and after scaling, with any auxiliary
random seed unchanged.  Positive homogeneity of ES multiplies every
selection regret by $s$.  Hence, for $\mathsf e\in\{\sync,\ind\}$,
\[
  \mathfrak R_{\mathsf e}(n,K;\cP_{K,p,r}(M_0,B))
  \ge s\,\mathfrak R_{\mathsf e}
    (n,K;\cP_{K,p,r}(M_{0,\star},1)).
\]
Theorems~\ref{lb:thm:sync-fano} and~\ref{lb:thm:ind-fano}, with
$\sigma=1/2$ in the synchronized construction, give the lower
bounds on the common class.  Since $s$ is independent of $K$ and $n$,
these imply the required lower bounds on the target class.
Theorems~\ref{thm:sync-upper} and~\ref{thm:ind-upper} give its upper
bounds.  Substituting $n=N/(K+1)$ proves
\eqref{eq:total-budget-rates}.

The independent lower bound with the additional information
$P_0$ and $(q_j)_{j=0}^K$ is proved in
Appendix~\ref{app:known-quantiles}.

\section{Additional Fixed-Budget Results}
\label{app:additional-fixed-budget}

\subsection{Synchronized Empirical ES}
\label{app:empirical-es}

\begin{corollary}[Empirical ES under bounded contrasts]
\label{cor:empirical-sync}
Fix $\alpha\in(0,1)$, $1<p<2$, and $M_0,B>0$.
Under synchronized evaluation, define, for $j=0,\ldots,K$,
\[
  \widehat\rho_j^{\mathrm{emp}}
  :=\inf_{t\in\R}
    \frac1n\sum_{i=1}^n\ell(L_{i,j},t),
  \qquad
  \widehat j_{\mathrm{emp}}
  :=\min\operatorname*{arg\,min}_{j\in[K]}
    \widehat\rho_j^{\mathrm{emp}}.
\]
There are constants $c,C>0$, depending only on
$(\alpha,p,M_0,B)$, such that, for $K\ge2$ and
$n\ge c\log(2K)$,
\[
  \sup_{P\in\cP_{K,p,\infty}(M_0,B)}
  \E_P\!\left[
    \rho_{\widehat j_{\mathrm{emp}}}-\rho_\star
  \right]
  \le C\sqrt{\frac{\log(2K)}n}.
\]
The selector uses all observations and requires no
moment-dependent tuning.
\end{corollary}

\begin{proof}
Put $\kappa=\min\{\alpha,\tau\}$ and
\[
  Q_{\mathrm{emp}}
  :=\left(\frac{4\overline M}{\kappa}\right)^{1/p}.
\]
This radius is used only in the proof.
For each arm, write
\[
  P_{n,j}f:=\frac1n\sum_{i=1}^n f(L_{i,j}),
  \qquad
  \widehat F_{n,j}(t)
  :=\frac1n\sum_{i=1}^n\1_{\{L_{i,j}\le t\}}.
\]
Define
\[
  h_t(z):=\ell(z,t)-\ell(z,0),\qquad
  c_j:=\inf_{|t|\le Q_{\mathrm{emp}}}P_jh_t,\qquad
  \widehat c_j:=
  \inf_{|t|\le Q_{\mathrm{emp}}}P_{n,j}h_t.
\]
The moment bound places a population RU minimizer in this
interval, so
\[
  \rho_j=\tau^{-1}\E(L_j)_++c_j.
\]
The empirical-process calculation in the proof of
Lemma~\ref{lem:ru-excess} gives
\[
  |\widehat c_j-c_j|
  \le
  \sup_{|t|\le Q_{\mathrm{emp}}}|(P_{n,j}-P_j)h_t|
  \le
  \frac{Q_{\mathrm{emp}}}{\tau}
  \|\widehat F_{n,j}-F_{L_j}\|_\infty.
\]

Set
\[
  D_{i,j}^{(0)}
  :=\ell(L_{i,j},0)-\ell(L_{i,0},0)
  =\frac{(L_{i,j})_+-(L_{i,0})_+}{\tau},
\]
and define the constrained comparison
\[
  \widetilde\theta_j
  :=\frac1n\sum_{i=1}^n D_{i,j}^{(0)}
    +\widehat c_j-\widehat c_0.
\]
The exact decomposition gives
\[
\begin{aligned}
  \widetilde\theta_j-\theta_j
  &=
  \frac1n\sum_{i=1}^n D_{i,j}^{(0)}
  -\E D_{1,j}^{(0)}\\
  &\quad+
  (\widehat c_j-c_j)-(\widehat c_0-c_0).
\end{aligned}
\]
Since $|D_{i,j}^{(0)}|\le B/\tau$, Hoeffding's inequality and
the Dvoretzky--Kiefer--Wolfowitz inequality, followed by union
bounds and integration, yield
\[
  \E_P\max_{j\in[K]}
  |\widetilde\theta_j-\theta_j|
  \le C\sqrt{\frac{\log(2K)}n}.
\]

Let $\mathcal G$ be the event
\[
  \max_{0\le j\le K}
  \|\widehat F_{n,j}-F_{L_j}\|_\infty
  \le\kappa/4.
\]
Markov's inequality gives
$F_{L_j}(-Q_{\mathrm{emp}})\le\kappa/4$ and
$F_{L_j}(Q_{\mathrm{emp}})\ge1-\kappa/4$.
On $\mathcal G$, this implies
$\widehat F_{n,j}(-Q_{\mathrm{emp}})<\alpha<
\widehat F_{n,j}(Q_{\mathrm{emp}})$ for every arm.
Thus all empirical RU minimizers lie in
$[-Q_{\mathrm{emp}},Q_{\mathrm{emp}}]$, and hence
\[
  \widehat\rho_j^{\mathrm{emp}}
  -\widehat\rho_0^{\mathrm{emp}}
  =\widetilde\theta_j.
\]
Moreover,
\[
  \Pp_P(\mathcal G^c)
  \le2(K+1)\exp(-n\kappa^2/8).
\]
On $\mathcal G$, the deterministic selection inequality bounds
regret by twice the maximum relative estimation error above.
On $\mathcal G^c$, bounded contrasts and the monotonicity and
translation equivariance of ES give regret at most $2B$.
Therefore,
\[
  \E_P[
    \rho_{\widehat j_{\mathrm{emp}}}-\rho_\star
  ]
  \le
  C\sqrt{\frac{\log(2K)}n}
  +4B(K+1)\exp(-n\kappa^2/8).
\]
For sufficiently large $c$, the second term is absorbed into
the first whenever $n\ge c\log(2K)$.
\end{proof}

\subsection{Independent Lower Bound with Known Quantiles}
\label{app:known-quantiles}

For the strengthened lower bound in
Theorem~\ref{thm:main-fixed-budget}, allow selectors to use
$P_0$ and the lower generalized quantiles $(q_j)_{j=0}^K$
in addition to observations from $\cE_{\ind,n}(P)$.
We construct a family with the same reference marginal and the same
$\alpha$-quantiles under every hypothesis, while changing only the
special candidate's tail law.

For sufficiently large $s_{\mathrm{tail}}\ge1$, set
\[
  \pi:=s_{\mathrm{tail}}^{-p}<\tau,
  \qquad
  \eta:=\frac14s_{\mathrm{tail}}^{p/r-1}.
\]
To lower the conditional mean without changing the tail mass,
we tilt the uniform density on $[0,1]$. The tilted density
$f_\eta$ and its CDF $F_\eta$ are
\[
  f_\eta(u):=1+\eta(1-2u),
  \qquad
  F_\eta(u):=u+\eta u(1-u).
\]
The density is positive since $\eta\le1/4$. The CDF agrees with
the uniform CDF at both endpoints and lies above it in the interior.
Let $I\sim\operatorname{Bernoulli}(\pi)$ and
$U\sim\operatorname{Unif}[0,1]$ be independent.
Under hypothesis $v\in[K]$, define
\[
  L_0=Is_{\mathrm{tail}}(1+U),\qquad
  L_j=L_0\quad(j\ne v),\qquad
  L_v=Is_{\mathrm{tail}}
      \bigl(1+F_\eta^{-1}(U)\bigr).
\]
The comparison law uses $L_j=L_0$ for every candidate.

Put $V:=F_\eta^{-1}(U)$. Since $U=F_\eta(V)$,
$0\le U-V=\eta V(1-V)\le\eta/4$.
On the tail event, the loss difference is therefore at most
$s_{\mathrm{tail}}\eta/4$. The choice of $\eta$ gives
$\pi^{1/r}s_{\mathrm{tail}}\eta=1/4$, so
\[
  \E|L_0|^p
  =C_p:=\int_0^1(1+u)^p\,du,
  \qquad
  \|L_v-L_0\|_{L^r}\le\frac1{16},
\]
with the same bound for $r=\infty$.
Multiplying all losses by
\[
  s:=\min\left\{
    1,\left(\frac{M_0}{C_p}\right)^{1/p},16B
  \right\}>0
\]
therefore places the family in $\cP_{K,p,r}(M_0,B)$.
This factor is independent of $n$ and $K$.

Before scaling, each loss is nonnegative with mass $1-\pi>\alpha$
at zero. Its lower $\alpha$-quantile is therefore zero, so
$\ES_\alpha(L_j)=\E L_j/\tau$ for $j=0,\ldots,K$.
The area between the CDFs of $U$ and $V$ gives
$\E U-\E V=\int_0^1(F_\eta(u)-u)\,du=\eta/6$.
Multiplying by $\pi s_{\mathrm{tail}}/\tau$ gives the common
positive ES gap
\[
  \Delta
  =\frac{\pi s_{\mathrm{tail}}\eta}{6\tau}
  =\frac{s_{\mathrm{tail}}^{-a}}{24\tau}.
\]
Only the special candidate marginal differs from the comparison
law. Its KL divergence is bounded by
\[
\begin{aligned}
  \pi\int_0^1 f_\eta(u)\log f_\eta(u)\,du
  &\le
  \pi\int_0^1(f_\eta(u)-1)^2\,du\\
  &=\frac{\pi\eta^2}{3}
   =\frac{s_{\mathrm{tail}}^{-d}}{48}.
\end{aligned}
\]
Scaling leaves KL unchanged.
Under independent evaluation, the observation KL is thus at
most $n s_{\mathrm{tail}}^{-d}/48$.

Choose
$s_{\mathrm{tail}}=(n/\log K)^{1/d}$.
For $n\ge c_0\log K$ with sufficiently large $c_0$,
all preceding conditions hold, and the observation KL is at
most $(1/48)\log K$.
Lemma~\ref{lb:lem:fano} gives error probability at least $1/2$
for some hypothesis when $K\ge8$.
After scaling, every incorrect selection has regret $s\Delta$,
so the expected regret is at least
\[
  \frac{s}{48\tau}
  \left(\frac{\log K}{n}\right)^{\gamma(p,r)}.
\]

For each fixed $(n,K)$, the reference marginal is identical
under all hypotheses and the comparison law, and
$q_j=0$ for every $j=0,\ldots,K$.
Revealing $P_0$ and $(q_j)_{j=0}^K$ therefore leaves the
testing problem and the lower bound unchanged.

\subsection{The First-Moment Endpoint}

For this subsection, define $\cP_{K,1,r}(M_0,B)$ by
\eqref{eq:reference-moment}--\eqref{eq:contrast-moment} with $p=1$.
The corresponding constants are
\[
  \overline M=M_0+B,\qquad
  Q=1+\frac{\overline M}{\kappa}.
\]

\begin{proposition}[Fixed-budget rates at $p=1$]
\label{prop:first-moment-endpoint}
Fix $\alpha\in(0,1)$, $2\le r\le\infty$, and $M_0,B>0$.
There are constants $c,C,c_0>0$, depending only on these
parameters, such that, for $K\ge8$ and $n\ge c_0\log K$,
\[
  c\sqrt{\frac{\log K}{n}}
  \le
  \mathfrak R_{\sync}
  \bigl(n,K;\cP_{K,1,r}(M_0,B)\bigr)
  \le
  C\sqrt{\frac{\log K}{n}},
\]
and
\[
  c\left(\frac{\log K}{n}\right)^{\gamma(1,r)}
  \le
  \mathfrak R_{\ind}
  \bigl(n,K;\cP_{K,1,r}(M_0,B)\bigr)
  \le
  C\left(\frac{\log K}{n}\right)^{\gamma(1,r)},
\]
where $\gamma(1,r)=(1-1/r)/(3-2/r)$.
For the class $\cP_{K,1,\infty}(M_0,B)$, the conclusion of
Corollary~\ref{cor:empirical-sync} also holds with $p=1$.
\end{proposition}

\begin{proof}
Every marginal has first absolute moment at most
$\overline M=M_0+B$, so the quantile bounds and the proof of
Lemma~\ref{lem:ru-excess} remain valid.
The synchronized upper-bound proof uses only this quantile
bound and the second moment of the paired score difference.

For independent evaluation, the variance and relative-bias
arguments give, with $x=\log(2K)/n$,
\[
  C\left\{
    T^{-(1-1/r)}
    +T^{1/2}\sqrt{x}
    +Tx+\sqrt{x}
  \right\}.
\]
Choosing $T=2Q+1+x^{-1/(3-2/r)}$ gives the stated exponent.
Thus the proofs of Theorems~\ref{thm:sync-upper}
and~\ref{thm:ind-upper} extend to this endpoint.
For bounded contrasts, the proof of
Corollary~\ref{cor:empirical-sync} also applies with the
first-moment bound.

The construction in Appendix~\ref{app:known-quantiles}
remains valid at $p=1$ and gives the independent lower bound.
For the synchronized lower bound, Jensen's inequality gives
\[
  \cP_{K,3/2,r}(M_0^{3/2},B)
  \subseteq
  \cP_{K,1,r}(M_0,B).
\]
The synchronized lower bound in
Theorem~\ref{thm:main-fixed-budget}, applied to the smaller
class, is also a lower bound on the larger class.
\end{proof}

\subsection{Minimax Rates for Two Candidates}
\label{app:two-candidates}

\begin{twocandidatecorollary}[Two candidates]
Fix $\alpha\in(0,1)$, $1<p<2$, $2\le r\le\infty$, and $M_0,B>0$.
There are constants $c,C>0$, depending only on
$(\alpha,p,r,M_0,B)$, such that, for every integer $n\ge1$,
\[
\begin{aligned}
c n^{-1/2}
&\le \mathfrak R_{\sync}\bigl(n,2;\cP_{2,p,r}(M_0,B)\bigr)
\le C n^{-1/2},\\
c n^{-\gamma(p,r)}
&\le \mathfrak R_{\ind}\bigl(n,2;\cP_{2,p,r}(M_0,B)\bigr)
\le C n^{-\gamma(p,r)}.
\end{aligned}
\]
The same inequalities hold for the corresponding minimax risks
when the class is restricted to $L_j\ge0$, $j=0,1,2$, and selectors
additionally receive $P_0$ and the lower generalized quantiles
$(q_0,q_1,q_2)$.
They also extend to $p=1$ with the class defined in
Proposition~\ref{prop:first-moment-endpoint}.
\end{twocandidatecorollary}

\begin{proof}
Recall $\tau=1-\alpha$, $a=p(1-1/r)$, and $d=p+2-2p/r$, so
$\gamma(p,r)=a/d$.
Theorem~\ref{thm:main-fixed-budget} gives the upper bounds for $K=2$
and sufficiently large $n$. For the remaining finitely many sample
sizes, regret is at most $2B\tau^{-1/r}$ by
Lemma~\ref{lem:ES-diameter}; enlarging $C$ covers every $n\ge1$.
Restricting the class or providing additional information cannot
increase these upper bounds.

For the lower bounds, let $P_v$, $v\in\{1,2\}$, be two joint laws
with candidate $v$ uniquely best and common gap $\Delta>0$.
Let $Q_v$ be their observation laws and $\bar Q$ a common comparison law.
The total variation distance is
$\operatorname{TV}(Q_1,Q_2):=\sup_A|Q_1(A)-Q_2(A)|$,
where $A$ ranges over measurable events.
If~$\max_v\KL(Q_v\|\bar Q)\le1/32$, Pinsker's inequality and
the triangle inequality give $\operatorname{TV}(Q_1,Q_2)\le1/4$.
Binary testing then yields, also for randomized selectors,
\[
\max_v\E_{Q_v}
 [\rho_{\widehat j}(P_v)-\rho_\star(P_v)]
\ge\frac{\Delta}{2}\{1-\operatorname{TV}(Q_1,Q_2)\}
\ge\frac{3\Delta}{8}.
\]

\emph{Synchronized evaluation.}
For this construction, set $\zeta_0=\tau/2$ and
$\delta_0=\zeta_0/(8\sqrt n)$.
Under hypothesis $v\in\{1,2\}$, let $P_v$ be the joint law of
$L_0=0$ and $L_j=BZ_j$, $j=1,2$, where independent $Z_j$ have
Bernoulli parameters $\zeta_0-\delta_0\1_{\{j=v\}}$.
These nonnegative losses satisfy $\E|L_0|^p=0$ and
$|L_j-L_0|\le B$.
Their mass at zero exceeds $\alpha$, so $q_0=q_1=q_2=0$.
Consequently $\rho_j=\E L_j/\tau$, and the common gap is
$\Delta=B\delta_0/\tau=B/(16\sqrt n)$.
Let $Q_v=P_v^{\otimes n}$ and let $\bar Q$ be the same observation
law with $\delta_0=0$. Then
\[
\KL(Q_v\|\bar Q)
\le\frac{n\delta_0^2}{\zeta_0(1-\zeta_0)}
=\frac{\zeta_0}{64(1-\zeta_0)}
\le\frac1{64}.
\]
The binary bound gives regret at least $(3B/128)n^{-1/2}$.

\emph{Independent evaluation.}
Use the unscaled tilted-tail family in
Appendix~\ref{app:known-quantiles} with $K=2$.
Let $C_p=\int_0^1(1+u)^p\,du$ and choose
\[
s_{\mathrm{tail}}=(2/\tau)^{1/p}n^{1/d},
\qquad
s=\min\{(M_0/C_p)^{1/p},16B\}>0.
\]
Multiply every loss by $s$ and let $P_v$ denote the resulting joint law,
with common reference marginal $P_0$.
For every $n\ge1$, $s_{\mathrm{tail}}\ge1$,
$\pi=s_{\mathrm{tail}}^{-p}\le\tau/2<\tau$, and
$\eta=\tfrac14s_{\mathrm{tail}}^{p/r-1}\le1/4$,
so the conditions used in that construction hold.
Its moment calculation gives
\[
\E|L_0|^p=s^pC_p\le M_0,
\qquad
\max_{j=1,2}\|L_j-L_0\|_{L^r}\le s/16\le B,
\]
including $r=\infty$.
The losses are nonnegative and their common atom at zero has mass
$1-\pi>\alpha$, so $q_0=q_1=q_2=0$.
For $Q_v=\cE_{\ind,n}(P_v)$ and $\bar Q=P_0^{\otimes3n}$,
the gap and KL calculations in the cited appendix give
\[
\begin{aligned}
\Delta
&=\frac{s}{24\tau}s_{\mathrm{tail}}^{-a}
=\frac{s}{24\tau}
  \left(\frac{\tau}{2}\right)^{1-1/r}n^{-\gamma(p,r)},\\
\KL(Q_v\|\bar Q)
&\le \frac{n s_{\mathrm{tail}}^{-d}}{48}
 = \frac1{48}\left(\frac{\tau}{2}\right)^{d/p}
 \le \frac1{48}.
\end{aligned}
\]
Since $s$ is positive and independent of $n$, the binary bound gives
the required independent lower rate.

For each fixed $n$ within either construction, $P_0$ and
$(q_0,q_1,q_2)=(0,0,0)$ are identical across the two hypotheses.
Revealing them therefore leaves the testing bounds unchanged.
The same constructions work at $p=1$; the upper-bound arguments
extend to this endpoint, including $K=2$, as shown in the proof of
Proposition~\ref{prop:first-moment-endpoint}.
\end{proof}

\section{Pairing Each Candidate with the Reference}
\label{app:reference-pairing}

Let $P_{0j}$ denote the joint law of $(L_0,L_j)$ under $P$.
For each candidate $j$, observe $n$ independent pairs with law
$P_{0j}$, independently across candidates. The observation law is
\begin{equation}
  \cE_{\mathrm{pair},n}(P)
  :=\bigotimes_{j=1}^K P_{0j}^{\otimes n}.
  \label{eq:pair-experiment}
\end{equation}
Define $\mathfrak R_{\mathrm{pair}}(n,K;\cP)$ by
\eqref{eq:fixed-budget-risk}, with selectors based on these pairs.

\begin{corollary}[Pairing each candidate with the reference]
\label{cor:reference-pairing}
Fix $\alpha\in(0,1)$, $1<p<2$, and $M_0,B>0$.
For every $2\le r\le\infty$, $K\ge8$, and $n\ge1$,
\begin{equation}
  \mathfrak R_{\mathrm{pair}}
  \bigl(n,K;\cP_{K,p,r}(M_0,B)\bigr)
  \asymp
  \min\!\left\{1,\sqrt{\frac{\log K}{n}}\right\},
  \label{eq:pair-minimax-rate}
\end{equation}
where the comparison constants depend only on
$(\alpha,p,M_0,B)$.
The lower bound also holds when the reference marginal $P_0$
is known exactly.
Under unit evaluation costs, $N=2Kn$, so equivalently the risk
is of order $\min\{1,\sqrt{K\log K/N}\}$.
\end{corollary}

\begin{proof}[Proof of Corollary~\ref{cor:reference-pairing}]
\textbf{Upper bound.}
For $n=1$, any candidate has regret at most $2B/\tau$ by
Lemma~\ref{lem:ES-diameter}. For $n\ge2$, write
$(L_{i,0}^{(j)},L_{i,j})$ for pair $i$ of candidate $j$.
Split each sample of pairs into two folds of size
$m=\lfloor n/2\rfloor$, discarding one pair if $n$ is odd.
On the first fold, fit the candidate and reference thresholds
$\widehat q_j$ and $\widehat q_0^{(j)}$ as in
Appendix~\ref{app:sync-upper}. Each candidate now has its own
fitted reference threshold.

On the second fold, let
$D_{i,j}^{\mathrm{pair}}:=\ell(L_{i,j},\widehat q_j)
-\ell(L_{i,0}^{(j)},\widehat q_0^{(j)})$.
Conditional on all fitting folds, these differences are independent
across $i$ for each $j$, with mean
$\mu_j:=G_{L_j}(\widehat q_j)-G_{L_0}(\widehat q_0^{(j)})$
and second moment at most $V_{\mathrm{sync}}$ by
Lemma~\ref{lem:sync-score-moment}.
Let $\widehat\theta_j^{1\to2}$ be their average after clipping
each difference at $H_K=\sqrt{V_{\mathrm{sync}}m/\log(2K)}$.
The clipping bias and maximal Bernstein bounds in the proof of
Theorem~\ref{thm:sync-upper} apply conditionally to all $K$ averages.
Taking expectations gives
\[
  \E_P\max_{j\in[K]}|\widehat\theta_j^{1\to2}-\mu_j|
  \le C\sqrt{\frac{\log(2K)}m}.
\]
Put $e_j:=G_{L_j}(\widehat q_j)-\rho_j$ and
$e_0^{(j)}:=G_{L_0}(\widehat q_0^{(j)})-\rho_0$.
These quantities are nonnegative, and
\[
  \mu_j-\theta_j=e_j-e_0^{(j)},
  \qquad
  \max_{j\in[K]}|\mu_j-\theta_j|
  \le\max_{j\in[K]}\max\{e_j,e_0^{(j)}\}.
\]
Lemma~\ref{lem:ru-excess}, applied to the $2K$ fitted objectives,
bounds the expectation on the right by
$C\sqrt{\log(4K)/m}$.
Define $\widehat\theta_j^{2\to1}$ by interchanging the folds and set
$\widehat\theta_j^{\mathrm{pair}}
:=(\widehat\theta_j^{1\to2}+\widehat\theta_j^{2\to1})/2$.
The same bound holds in each direction; the triangle inequality gives
\[
  \sup_{P\in\cP_{K,p,r}}
  \E_P\max_{j\in[K]}|\widehat\theta_j^{\mathrm{pair}}-\theta_j|
  \le C\sqrt{\frac{\log K}{n}}.
\]
Select the smallest index minimizing
$\widehat\theta_j^{\mathrm{pair}}$.
The deterministic inequality
$\rho_{\widehat j}-\rho_\star
\le2\max_{j\in[K]}|\widehat\theta_j^{\mathrm{pair}}-\theta_j|$
and the deterministic bound $2B/\tau$ prove the upper bound
for $n\ge2$.  The case $n=1$ follows from $\log K>1$.
All constants used here depend only on $(\alpha,p,M_0,B)$,
not on $r$.

\textbf{Lower bound.}
Use the family in~\eqref{lb:eq:sync-family} with
$\sigma_{\max}=1$, $\sigma=1/2$, and $\zeta_0=1/2$.
For the prescribed moment bounds, set
\[
  s:=\min\left\{1,
       \left(\frac{M_0}{M_{0,\mathrm{sync}}}\right)^{1/p},
       \frac{B}{\sigma}\right\}>0,
\]
and let $\widetilde P_v$ and $\widetilde P_\circ$ be the laws
obtained by multiplying every loss under $P_v^{\mathrm{sync}}$
and $P_\circ^{\mathrm{sync}}$ by $s$.
Their reference $p$th moments are at most $M_0$, and all contrasts
are bounded by $s\sigma\le B$; hence these laws belong to
$\cP_{K,p,r}$ for every permitted $r$.
Only the pair marginal indexed by $v$ differs from the comparison
law.  Tensorization, data processing, invariance of KL under
positive scaling, and Lemma~\ref{lb:lem:sync-kl} give
\[
  \begin{aligned}
    &\KL\!\left(
      \cE_{\mathrm{pair},n}(\widetilde P_v)
      \,\middle\|\,
      \cE_{\mathrm{pair},n}(\widetilde P_\circ)\right)\\
    &\qquad
      =n\sum_{j=1}^K
        \KL\!\left((\widetilde P_v)_{0j}
        \,\middle\|\,(\widetilde P_\circ)_{0j}\right)
      \le4n\delta_0^2.
  \end{aligned}
\]
Choose $\delta_0=\min\{1/4,\sqrt{\log K/(32n)}\}$.
Then $0<\delta_0\le1/4$ and the last bound is at most
$(1/8)\log K$ for every $n\ge1$.
Lemma~\ref{lb:lem:fano} yields error probability at least $1/2$
for some $v$, including for randomized selectors.
By Lemma~\ref{lb:lem:bernoulli-es} and positive homogeneity of ES,
candidate $v$ is uniquely best under $\widetilde P_v$, and every
other candidate has gap at least $s c_\alpha\sigma\delta_0$.
Consequently,
\[
  \mathfrak R_{\mathrm{pair}}(n,K;\cP_{K,p,r})
  \ge\frac{s c_\alpha\sigma}{2}\delta_0
  \ge\frac{s c_\alpha\sigma}{2\sqrt{32}}
       \min\!\left\{1,\sqrt{\frac{\log K}{n}}\right\}.
\]
The constants $s$ and $c_\alpha$ can be chosen independently
of $r$, $K$, and $n$, proving the stated lower bound.
The reference law is $\mathsf N(0,s^2)$ under every hypothesis
and the comparison law.  Revealing it therefore leaves the Fano
argument unchanged.
Substituting $n=N/(2K)$ gives the cost formulation.
\end{proof}

\section{Adaptive Fixed-Confidence Upper Bounds}
\label{app:fixed-confidence-upper}

When all confidence bounds are valid, elimination gives the
gap-dependent cost.
Controlling the expected cost also requires accounting for runs
in which a confidence bound fails.
We therefore cap each run and restart with fresh data if it
returns no decision, choosing the error probabilities so that
the expected cost of later restarts is summable.
For a fixed instance with unique best arm, define
\[
  \Delta_j:=\rho_j-\rho_{j^\star},\qquad j\in[K],
  \qquad
  \Delta_{\min}:=\min_{j\ne j^\star}\Delta_j.
\]
Thus $\Delta_{j^\star}=0$ and $\Delta_j>0$ for every $j\ne j^\star$.

Within this section, $R$ indexes a capped run and $h$ a stage within that run;
$m_h$, $A_h$, $\varepsilon_{R,h}$, and $\beta_{R,h}$ denote the fold size,
active set, stage error budget, and confidence radius.
The exponent $\nu$ describes how evaluation counts grow as gaps shrink;
it is $2$ for synchronized evaluation and $1/\gamma$ for independent evaluation.

\subsection{A Capped Elimination Run}

Fix a nonnegative integer cap $R$, a run-level error budget
$\varepsilon_R\in(0,1/2)$, and a sufficiently large fixed initial fold
size $m_0$.  Start with $A_0=[K]$.  At internal stage
$h=0,\ldots,R$, let $m_h=2^hm_0$ and allocate
\[
  \varepsilon_{R,h}
  :=\frac{\varepsilon_R2^{-(h+1)}}
  {\sum_{u=0}^R2^{-(u+1)}}.
\]
Use two fresh folds of size $m_h$ for each active candidate and the
reference.  At each stage, use the prescribed-confidence estimator from the
corresponding upper-bound theorem with $n=2m_h$ and failure probability
$\varepsilon_{R,h}$, including its confidence-dependent threshold.
In the synchronized run, set
\begin{equation}
  \beta_{R,h}^{\mathrm{sync}}
  :=C_{\mathrm s}\sqrt{\frac{s_{R,h}}{m_h}},
  \qquad
  s_{R,h}:=\log\frac{2K}{\varepsilon_{R,h}}.
  \label{eq:sync-radius}
\end{equation}
In the independent run, set
\begin{equation}
  \beta_{R,h}^{\mathrm{ind}}
  :=C_{\mathrm i}\left(\frac{s_{R,h}}{m_h}\right)^\gamma.
  \label{eq:ind-radius}
\end{equation}
$C_{\mathrm s}$ and $C_{\mathrm i}$ are sufficiently large fixed constants
inherited from the synchronized and independent deviation bounds.  At stage
$h$, $\widehat\theta_{j,h}$ denotes the corresponding estimate for arm $j$,
and $\beta_{R,h}$ denotes $\beta_{R,h}^{\mathrm{sync}}$ or
$\beta_{R,h}^{\mathrm{ind}}$ according to the experiment.
Let $c_{\mathrm{dev}}$ be a fixed constant large enough for both
deviation bounds. The independent bound~\eqref{eq:ind-highprob} uses
$\log(2(K+1)/\varepsilon_{R,h})\le2s_{R,h}$, so the constants
$C_{\mathrm i}$ and $c_{\mathrm{dev}}$ absorb the factor of two.
If $m_h<c_{\mathrm{dev}}s_{R,h}$, make no elimination. Otherwise, update
\begin{equation}
  A_{h+1}
  :=\left\{j\in A_h:
  \widehat\theta_{j,h}-\beta_{R,h}
  \le\min_{k\in A_h}
  (\widehat\theta_{k,h}+\beta_{R,h})
  \right\}.
  \label{eq:elimination}
\end{equation}
The run returns immediately when one candidate remains.  If more than
one remains after stage $R$, it returns no decision.

\begin{lemma}[Correct elimination on a good run]
\label{lem:elimination}
Suppose that
$|\widehat\theta_{j,h}-\theta_j|\le\beta_{R,h}$
for every active arm at every executed stage satisfying
$m_h\ge c_{\mathrm{dev}}s_{R,h}$.
Then the best arm is never removed.
At each such stage, every active arm $j$ with
$\Delta_j>4\beta_{R,h}$ is removed.
A run whose cap allows these conditions to hold for every
remaining suboptimal arm returns the best arm.
\end{lemma}

\begin{proof}
At a stage with $m_h<c_{\mathrm{dev}}s_{R,h}$, no arm is removed.
At any other stage, if $j^\star\in A_h$, every $k\in A_h$ satisfies
\[
  \widehat\theta_{j^\star,h}-\beta_{R,h}
  \le\theta_{j^\star}
  \le\theta_k
  \le\widehat\theta_{k,h}+\beta_{R,h}.
\]
Hence $j^\star\in A_{h+1}$, and induction shows that the best arm is never
removed.  If $\Delta_j>4\beta_{R,h}$, then
\[
  \widehat\theta_{j,h}-\beta_{R,h}
  \ge\theta_j-2\beta_{R,h}
  >\theta_{j^\star}+2\beta_{R,h}
  \ge\widehat\theta_{j^\star,h}+\beta_{R,h},
\]
so $j$ is removed.
\end{proof}

\subsection{Restarts with Summable Error Probabilities}

Let
\[
  \varepsilon_R:=\frac{7\delta}{8}\,2^{-3(R+1)},
  \qquad R=0,1,2,\ldots.
\]
Run the capped procedures independently in increasing order of $R$,
always restarting from all candidates with fresh data, and stop at the
first returned candidate.  Since
$\sum_R\varepsilon_R<\delta$, a wrong output has probability at most
$\delta$ by Lemma~\ref{lem:elimination}.

Put
\begin{align}
  A_\delta&:=\log\frac{16K}{\delta},
  &
  \Lambda(P,\delta)
  &:=A_\delta+\log\left(e+\frac1{\Delta_{\min}}\right),
  \label{eq:restart-logs}\\
  \mathcal L(P,\delta)
  &:=1+\log\left(e+\frac1{\Delta_{\min}}\right)
  +\log(e+A_\delta).
  \notag
\end{align}

\begin{lemma}[Deterministic restart threshold]
\label{lem:restart-threshold}
Fix $c_1>0$ and $\nu>0$. The following bounds hold with a
numerical constant $c_2>0$ and a finite constant $C_\nu$
depending only on $c_1$, $\nu$, and the fixed initial fold size
$m_0$. Define
\begin{equation}
  R_\nu:=\min\left\{R\ge0:
  2^Rm_0\ge c_1\Delta_{\min}^{-\nu}(A_\delta+R+1)
  \right\}.
  \label{eq:Rbeta}
\end{equation}
Then $R_\nu<\infty$, its defining inequality holds for every
$R\ge R_\nu$, and
\begin{equation}
  R_\nu
  \le C_\nu\left\{
  1+\log\left(e+\frac1{\Delta_{\min}}\right)
  +\log(e+A_\delta)
  \right\}
  =C_\nu\mathcal L(P,\delta).
  \label{eq:Rbeta-bound}
\end{equation}
Moreover, uniformly for $h\le R$,
\begin{equation}
  s_{R,h}\le A_\delta+c_2(R+1).
  \label{eq:sRh-bound}
\end{equation}
\end{lemma}

\begin{proof}
Since $\sum_{u=0}^R2^{-(u+1)}\le1$,
$\varepsilon_{R,h}\ge\varepsilon_R2^{-(h+1)}$.
Substituting the run budget and using $h\le R$ gives
\eqref{eq:sRh-bound} with $c_2=4\log 2$.
The sequence $2^R/(A_\delta+R+1)$ is nondecreasing, so the
defining inequality persists
at every larger cap.

Set
$\omega:=\max\{1,c_1m_0^{-1}\Delta_{\min}^{-\nu}\}$,
$A:=A_\delta+1\ge1$, and
$\overline R:=\lceil2\log_2(4\omega A)\rceil$.  Then
$2^{\overline R}\ge16\omega^2A^2$ and
$A+\overline R\le10\omega A$.  Therefore
\[
  2^{\overline R}
  \ge \omega(A_\delta+\overline R+1)
  \ge c_1m_0^{-1}\Delta_{\min}^{-\nu}
      (A_\delta+\overline R+1).
\]
Multiplying by $m_0$ verifies the defining inequality at $\overline R$, so
$R_\nu\le\overline R$.  The definitions of $\omega$ and $A$ then give
\eqref{eq:Rbeta-bound}.
\end{proof}

\begin{lemma}[Generic restarted elimination bound]
\label{lem:generic-racing}
Let $\mathsf H_{R,h}$ denote the complete history before stage $h$
of run $R$, including earlier runs and the algorithm's randomization.
Suppose that, for fixed $C,\nu>0$ and every unique-best instance
$P\in\cP$, each executed stage with
$m_h\ge c_{\mathrm{dev}}s_{R,h}$ satisfies, almost surely,
\[
  \Pp_P\!\left(
    \max_{j\in A_h}|\widehat\theta_{j,h}-\theta_j|
    >\beta_{R,h}
    \,\middle|\,\mathsf H_{R,h}
  \right)
  \le\varepsilon_{R,h},
  \qquad
  \beta_{R,h}\le C(s_{R,h}/m_h)^{1/\nu}.
\]
Then the restart schedule is $\delta$-PAC on the unique-best
instances in $\cP$.  For every such $P$, it stops almost surely and satisfies
\begin{equation}
  \E_PN
  \le C_\nu\,\mathcal L(P,\delta)\Lambda(P,\delta)
  \sum_{j\ne j^\star}\Delta_j^{-\nu}+C_\nu K.
  \label{eq:generic-adaptive-upper}
\end{equation}
\end{lemma}

\begin{proof}
We separate the argument into correctness, the cost of good capped runs,
and the tail cost of later restarts.
Let $\mathcal R_R$ be the event that run $R$ is reached.
Let $\mathcal G_R$ be the event that, at every executed stage $h$
of run $R$ satisfying $m_h\ge c_{\mathrm{dev}}s_{R,h}$,
$|\widehat\theta_{j,h}-\theta_j|\le\beta_{R,h}$
for all $j\in A_h$.
Define $\mathcal B_R:=\mathcal R_R\cap\mathcal G_R^c$.
The conditional coverage bound and the stagewise error allocation give
$\Pp(\mathcal B_R)\le\varepsilon_R\Pp(\mathcal R_R)\le\varepsilon_R$.
A wrong output can occur only on some $\mathcal B_R$, so its probability is
at most $\sum_R\varepsilon_R<\delta$.

Choose $C_0\ge\max\{(8C)^\nu,c_{\mathrm{dev}}(2B/\tau)^\nu\}$.
For any suboptimal arm $j$, the bound $\Delta_j\le2B/\tau$
from Lemma~\ref{lem:ES-diameter} implies that
$m_h\ge C_0\Delta_j^{-\nu}s_{R,h}$ suffices for
$m_h\ge c_{\mathrm{dev}}s_{R,h}$. At such a stage,
$\beta_{R,h}\le C C_0^{-1/\nu}\Delta_j\le\Delta_j/8$.
On $\mathcal G_R$, Lemma~\ref{lem:elimination} then removes
$j$ if it is still active.

With $c_2=4\log 2$, take $c_1=C_0\max\{1,c_2\}$ in
Lemma~\ref{lem:restart-threshold}, and let $R_\nu$ be the
resulting threshold. Put $H_\nu:=A_\delta+c_2(R_\nu+1)$ and
$m_{j,\nu}^\star:=C_0\Delta_j^{-\nu}H_\nu$ for $j\ne j^\star$.

For $R\le R_\nu$, \eqref{eq:sRh-bound} and geometric growth of $m_h$ bound
the cumulative evaluations of arm $j$ on a good run by
$C\min\{2^Rm_0,m_{j,\nu}^\star\}$.
Before stopping on a good run, the best arm remains active,
$S_h:=A_h\setminus\{j^\star\}$ is nonempty, and
$|A_h|+1=|S_h|+2\le3|S_h|$.
Thus, after absorbing the fixed two-fold factor, the best-arm and reference
costs can be charged to active suboptimal arms.  All good runs with
$R\le R_\nu$ therefore cost at most
\[
  C(1+R_\nu)\sum_{j\ne j^\star}m_{j,\nu}^\star.
\]

For $R\ge R_\nu$, the choice of $c_1$ ensures that at stage $h=R$
we have $m_R\ge C_0\Delta_{\min}^{-\nu}s_{R,R}$.
On $\mathcal G_R$, every remaining suboptimal arm is therefore
eliminated by that stage. To reach run $R>R_\nu$, the preceding
run must have failed to maintain its confidence bounds. Thus
\[
  \mathcal R_R\subseteq\mathcal B_{R-1},
  \qquad
  \Pp(\mathcal R_R)\le\varepsilon_{R-1}.
\]
The events $\mathcal R_R$ are decreasing, so
$\Pp(\text{the procedure never stops})
=\lim_R\Pp(\mathcal R_R)=0$.
A capped run with cap $R$ costs at most $CK2^Rm_0$.
Combining the costs of good and bad runs with $R\le R_\nu$
and all runs with $R>R_\nu$ gives
\begin{align*}
  \E_PN
  &\le C(1+R_\nu)\sum_{j\ne j^\star}m_{j,\nu}^\star
  +CKm_0\sum_{R\le R_\nu}2^R\varepsilon_R
  +CKm_0\sum_{R>R_\nu}2^R\varepsilon_{R-1}.
\end{align*}
Both series are bounded because
$\varepsilon_R=(7\delta/64)2^{-3R}$.  Finally,
Lemma~\ref{lem:restart-threshold} gives
$R_\nu\le C_\nu\mathcal L(P,\delta)$ and
$H_\nu\le C_\nu\Lambda(P,\delta)$.  Substituting the definition of
$m_{j,\nu}^\star$ proves \eqref{eq:generic-adaptive-upper}.
\end{proof}

\begin{corollary}[Restarted elimination upper bounds]
\label{cor:racing-upper}
Both restarted procedures are $\delta$-PAC on the unique-best instances in
$\cP$.  For every such $P$, they stop almost surely and satisfy
\begin{align}
  \E_PN_{\sync}
  &\le C\,\mathcal L(P,\delta)\Lambda(P,\delta)
  \sum_{j\ne j^\star}\Delta_j^{-2}+CK,
  \label{eq:sync-adaptive-upper}
  \\
  \E_PN_{\ind}
  &\le C\,\mathcal L(P,\delta)\Lambda(P,\delta)
  \sum_{j\ne j^\star}\Delta_j^{-1/\gamma}+CK.
  \label{eq:ind-adaptive-upper}
\end{align}
\end{corollary}

\begin{proof}
Each stage uses fresh data independent of the preceding history.
Conditional on that history, Theorems~\ref{thm:sync-upper}
and~\ref{thm:ind-upper} therefore provide the coverage required
by Lemma~\ref{lem:generic-racing}.
When $m_h\ge c_{\mathrm{dev}}s_{R,h}$, the synchronized radius
\eqref{eq:sync-radius} is at most a constant multiple of
$(s_{R,h}/m_h)^{1/2}$.  Apply Lemma~\ref{lem:generic-racing} first with
$\nu=2$, then with $\nu=1/\gamma$ and the independent radius
\eqref{eq:ind-radius}.
\end{proof}

\section{Fixed-Confidence Lower Bounds}
\label{app:fixed-confidence-lower}

The lower-bound argument first converts the $\delta$-PAC requirement into
armwise information constraints.  It then applies the noisy-contrast family to
synchronized heterogeneous gaps and the remote-tail family to independent
evaluation.  The independent lower bound matches on equal or comparable-gap
classes; matching for arbitrary heterogeneous gaps remains open.

\subsection{Adaptive Information Inequality}

A synchronized round can reveal several losses on the same input.
We therefore apply the change-of-measure argument of
\citet[Lemma~1]{kaufmann2016complexity} to the joint observation
in each round.

\begin{lemma}[Adaptive change of measure]
\label{lem:adaptive-com}
Consider data distributions $P,Q$ under the same sampling and stopping rules.
Let $T$ be the stopping time, assumed almost surely finite under both
distributions.  Let $\mathsf H_t$ contain the algorithm's random seed and the
actions, observations, and stopping indicators through round $t$.
The seed has the same law under $P$ and $Q$ and is independent
of the underlying loss samples.
Let $A_t$ be the action or arm subset determined by
$\mathsf H_{t-1}$, and let
$P_{A_t}(\cdot\mid\mathsf H_{t-1})$ and
$Q_{A_t}(\cdot\mid\mathsf H_{t-1})$
be the conditional observation kernels.
For a terminal decision $\widehat j$ and an event $E$ measurable at stopping,
the data-processing inequality gives
\begin{equation}
  \operatorname{kl}(\Pp_P(E),\Pp_Q(E))
  \le\E_P\sum_{t\le T}
  \KL(P_{A_t}(\cdot\mid\mathsf H_{t-1})
  \|Q_{A_t}(\cdot\mid\mathsf H_{t-1})).
  \label{eq:adaptive-kl}
\end{equation}
In particular, suppose that, almost surely under $P$, the two
conditional observation kernels coincide whenever $j\notin A_t$,
and their KL divergence is at most $\kappa_j$ whenever $j\in A_t$.
If $N_j$ counts the observations containing $j$ up to stopping, then
\begin{equation}
  \kappa_j\E_PN_j
  \ge\operatorname{kl}(\Pp_P(E),\Pp_Q(E)).
  \label{eq:adaptive-count}
\end{equation}
\end{lemma}

\begin{proof}
Let $T_m:=T\wedge m$. Given the same history, the algorithm uses
the same action and stopping rules under $P$ and $Q$. Since the
random seed also has the same law, only the conditional observation
laws contribute to the KL chain rule:
\[
  \KL(\operatorname{Law}_P(\mathsf H_{T_m})
         \|\operatorname{Law}_Q(\mathsf H_{T_m}))
  =\E_P\sum_{t=1}^{T_m}
   \KL\!\left(P_{A_t}(\cdot\mid\mathsf H_{t-1})
     \,\middle\|\,Q_{A_t}(\cdot\mid\mathsf H_{t-1})\right).
\]
Set $E_m=E\cap\{T\le m\}$.  Its indicator is measurable with respect to
$\mathsf H_{T_m}$, so data processing gives the analogue of
\eqref{eq:adaptive-kl} for $E_m$.  Almost-sure stopping implies
$\Pp_P(E_m)\to\Pp_P(E)$ and $\Pp_Q(E_m)\to\Pp_Q(E)$.  Lower
semicontinuity of binary relative entropy and monotone convergence on
the right give \eqref{eq:adaptive-kl}.  If only observations containing
$j$ differ, the right-hand side is at most $\kappa_j\E_PN_j$, proving
\eqref{eq:adaptive-count}.
\end{proof}

\subsection{Synchronized Heterogeneous-Gap Lower Bound}

Fix $\sigma>0$ and use the function $\Psi_\sigma$ from
Lemma~\ref{lb:lem:bernoulli-es}.  On $[1/4,1/2]$, its increments are
comparable to $\sigma\abs{\zeta-\zeta'}$.

\begin{theorem}[Synchronized lower bound for prescribed gaps]
\label{thm:sync-adaptive-lower}
Fix $\delta\in(0,1/4)$.
There are fixed class constants and a constant $c>0$,
independent of $\delta$, such that, for every sufficiently small gap vector
$(\Delta_j)_{j=2}^K$, one can construct an instance $P$ with best arm
$1$ and suboptimality gaps exactly $(\Delta_j)_{j=2}^K$ for which every
$\delta$-PAC synchronized algorithm satisfies
\begin{equation}
  \E_PN
  \ge c\sigma^2\sum_{j=2}^K
  \Delta_j^{-2}\log\frac1\delta.
  \label{eq:sync-adaptive-lower}
\end{equation}
\end{theorem}

\begin{proof}
Choose $\zeta_\star=3/8$. For each $j\ge2$, choose $u_j\in(0,1/8)$
so that
\[
  \Psi_\sigma(\zeta_\star+u_j)-\Psi_\sigma(\zeta_\star)=\Delta_j.
\]
For sufficiently small $\Delta_j$, existence follows from continuity
and strict monotonicity; Lemma~\ref{lb:lem:bernoulli-es} also gives
$u_j\asymp\Delta_j/\sigma$.
Draw $C\sim\mathsf N(0,1)$ and, independently of $C$, mutually
independent signs $Z_1,\ldots,Z_K\in\{-1,1\}$ with
\[
  \Pp(Z_1=1)=\zeta_\star,
  \qquad
  \Pp(Z_j=1)=\zeta_\star+u_j,\quad j=2,\ldots,K.
\]
Set
\[
  L_0=C,\qquad L_j=C+\sigma Z_j,\quad j\in[K].
\]
This instance belongs to a fixed class with constants independent of $K$.

For each $j\ge2$, define $Q^{(j)}$ by changing
$\Pp(Z_j=1)$ to $\zeta_\star-u_j$ and leaving the other
distributions unchanged. Arm $j$ is then uniquely best.
An observation containing arm $j$ has one-step KL divergence at
most, for a fixed numerical constant $C_{\mathrm{kl}}$,
\[
  \operatorname{kl}(\zeta_\star+u_j,\zeta_\star-u_j)
  \le C_{\mathrm{kl}}u_j^2
  \lesssim \Delta_j^2/\sigma^2,
\]
whereas observations excluding arm $j$ have identical laws.  For
$E=\{\widehat j=1\}$, the PAC property gives
$\Pp_P(E)\ge1-\delta$ and $\Pp_{Q^{(j)}}(E)\le\delta$.  Applying
Lemma~\ref{lem:adaptive-com} yields
\[
  \E_PN_j
  \ge c\sigma^2\Delta_j^{-2}
  \operatorname{kl}(1-\delta,\delta)
  \ge c'\sigma^2\Delta_j^{-2}\log\frac1\delta.
\]
Summing the armwise bounds and using
$N\ge\sum_{j=2}^K N_j$ proves the theorem.
\end{proof}

\subsection{Independent Comparable-Gap Lower Bound}

For $s_{\mathrm{tail}}\ge1$, retain $A$, $\pi$, and $b$ from
Appendix~\ref{app:fixed-budget-lower} and extend~\eqref{lb:eq:F01} to
$t\in\{0,1,2\}$ by
\[
  F_t:=(1-\pi)\mathsf N(0,1)
  +\pi\mathsf N(A-tb,s_{\mathrm{tail}}^2).
\]
Introducing the mixture label and applying the data-processing
inequality gives
\begin{equation}
  \KL(F_0\|F_2)
  \le2\pi b^2/s_{\mathrm{tail}}^2=2s_{\mathrm{tail}}^{-d}.
  \label{eq:F02-kl}
\end{equation}

\begin{lemma}[Moment bounds and ES gaps for $F_0,F_1,F_2$]
\label{lem:F012-membership-gap}
There are fixed constants $0<c\le C<\infty$,
$M_{0,3},B_3$, and
$s_{\mathrm{tail},3}<\infty$, depending only on $(\alpha,p,r)$, such that
for every $s_{\mathrm{tail}}\ge s_{\mathrm{tail},3}$, any collection consisting of reference
marginal $F_0$ and $K$ candidate marginals chosen from
$\{F_0,F_1,F_2\}$ admits a common coupling satisfying the contrast
bounds in $\cP_{K,p,r}(M_{0,3},B_3)$, uniformly in $K$.  Moreover,
\[
  c\pi b\le\ES_\alpha(F_0)-\ES_\alpha(F_1)\le C\pi b,
  \qquad
  c\pi b\le\ES_\alpha(F_1)-\ES_\alpha(F_2)\le C\pi b.
\]
\end{lemma}

\begin{proof}
Draw $I_{\mathrm{rem}}\sim\operatorname{Bernoulli}(\pi)$ and
$W\sim\mathsf N(0,1)$ independently.
On $\{I_{\mathrm{rem}}=0\}$, set all arms equal to $W$;
on $\{I_{\mathrm{rem}}=1\}$, set the reference to
$A+s_{\mathrm{tail}}W$ and a level-$t$ arm to
$A-tb+s_{\mathrm{tail}}W$.  Since $b=o(s_{\mathrm{tail}})$ for finite $r$ and $b=1$ for
$r=\infty$, $A-2b\ge2s_{\mathrm{tail}}$ for all sufficiently large $s_{\mathrm{tail}}$.  The moment
and quantile-bound arguments of Lemma~\ref{lb:lem:remote-membership}
are therefore uniform over $t\in\{0,1,2\}$.

Under this coupling, a level-$t$ candidate satisfies
$L_j-L_0=-tbI_{\mathrm{rem}}$, so
$\|L_j-L_0\|_{L^r}=tb\pi^{1/r}=t\le2$,
including $r=\infty$.

For the ES gaps, couple $Z_t\sim F_t$ and $Z_{t+1}\sim F_{t+1}$
for $t=0,1$ so that $Z_t=Z_{t+1}+bI_{\mathrm{rem}}$.  The upper dual bound is $\pi b/\tau$.  For the lower
bound, use the dual optimizer of $Z_{t+1}$ as in
Lemma~\ref{lb:lem:remote-es}.  The remote center is at least
$A-2b\ge2s_{\mathrm{tail}}$, while all quantiles remain in a fixed compact interval, so
the conditional exceedance probability is bounded below by a positive
constant.
\end{proof}

\begin{theorem}[Independent adaptive lower bound for comparable gaps]
\label{thm:ind-adaptive-lower}
Fix $\delta\in(0,1/4)$.
There are fixed class constants and a constant $c>0$,
independent of $\delta$, such that, for every sufficiently small $\Delta>0$ and $K\ge2$, there
is an independent-evaluation instance $P$ with $K-1$ suboptimal arms, all
with gaps comparable to $\Delta$, on which every $\delta$-PAC algorithm
satisfies
\begin{equation}
  \E_PN
  \ge c(K-1)\Delta^{-1/\gamma}\log\frac1\delta.
  \label{eq:ind-equal-lower}
\end{equation}
\end{theorem}

\begin{proof}
Choose $s_{\mathrm{tail}}$ so that $\Delta\asymp\pi b=s_{\mathrm{tail}}^{-a}$, equivalently
$s_{\mathrm{tail}}^d\asymp\Delta^{-1/\gamma}$.  Let the reference have marginal $F_0$,
let arm one have marginal $F_1$, and let each arm $j\ge2$ have marginal
$F_0$.  Lemma~\ref{lem:F012-membership-gap} places this base instance
and the alternatives below in one fixed class, and all suboptimal gaps
are comparable to $\Delta$.

For each $j\ge2$, define $Q^{(j)}$ by changing only arm $j$ from $F_0$
to $F_2$.  Arm $j$ is uniquely best, and \eqref{eq:F02-kl} bounds each
observation's KL divergence by $2s_{\mathrm{tail}}^{-d}$.  With
$E=\{\widehat j=1\}$, Lemma~\ref{lem:adaptive-com} gives
\[
  2s_{\mathrm{tail}}^{-d}\E_PN_j
  \ge\operatorname{kl}(1-\delta,\delta)
  \ge c\log\frac1\delta.
\]
Thus $\E_PN_j\ge cs_{\mathrm{tail}}^d\log(1/\delta)$ for each $j\ge2$.
Summing these bounds and using $N\ge\sum_{j=2}^K N_j$ and
$s_{\mathrm{tail}}^d\asymp\Delta^{-1/\gamma}$ proves
\eqref{eq:ind-equal-lower}.
\end{proof}

\begin{corollary}[Evaluation counts for comparable ES gaps]
\label{cor:gap-exponent}
There exist fixed $c_-,c_+>0$ and a sequence of classes
with the same numerical constants such that, for all sufficiently small
$\Delta$ and $\delta\in(0,1/4)$,
\begin{align*}
  \mathfrak C_{\mathrm{sync}}
  (\delta;\cQ_K^{\mathrm{eq}}(\Delta;c_-,c_+))
  &=\widetilde\Theta\left(
  K\Delta^{-2}\log\frac1\delta\right),\\
  \mathfrak C_{\mathrm{ind}}
  (\delta;\cQ_K^{\mathrm{eq}}(\Delta;c_-,c_+))
  &=\widetilde\Theta\left(
  K\Delta^{-1/\gamma}\log\frac1\delta\right).
\end{align*}
Here $\widetilde\Theta$ suppresses additional logarithmic or
iterated-logarithmic factors in $K$, $1/\delta$, and $1/\Delta$, beyond the
displayed $\log(1/\delta)$.  The powers of $\Delta$ match; optimizing the
additional logarithmic factors remains open.
\end{corollary}

\begin{proof}
For the synchronized construction, take equal base gaps of order $\Delta$.
Lemma~\ref{lb:lem:bernoulli-es} then keeps every positive gap under a
one-arm alternative within fixed multiples of $\Delta$.
For the independent construction, Lemma~\ref{lem:F012-membership-gap}
makes both consecutive gaps among $F_0,F_1,F_2$ of order
$\pi b\asymp\Delta$, and hence the same holds for every positive gap
under a one-arm alternative.
Thus fixed $c_-,c_+$ can be chosen so that all base and alternative
instances in both constructions belong to
$\cQ_K^{\mathrm{eq}}(\Delta;c_-,c_+)$.
Take the maxima of the reference-moment and contrast bounds for the synchronized
and independent hard families.  Both lower constructions then lie in the same
fixed class, while the uniform elimination upper bounds apply to that class.
Combining the corresponding upper and lower bounds proves the claim.
\end{proof}

\begin{remark}[Boundary of the independent adaptive lower bound]
The upper bound \eqref{eq:ind-adaptive-upper} holds for arbitrary gap
vectors, whereas Corollary~\ref{cor:gap-exponent} gives a matching lower
bound only on equal or comparable-gap bands.  In the remote construction, a tail component of mass $\pi$
and scale $s_{\mathrm{tail}}$ shifted by $b_j$ gives
$\Delta_j\asymp\pi b_j$ and, writing $\kappa_j$ for the
corresponding per-arm KL divergence,
$\kappa_j\lesssim\pi b_j^2/s_{\mathrm{tail}}^2$.
Choosing these parameters so that both moment bounds are attained
up to constants gives $\pi\asymp s_{\mathrm{tail}}^{-p}$ and
$b_j\asymp s_{\mathrm{tail}}^{p/r}$ for $r<\infty$,
with $b_j\asymp1$ for $r=\infty$.
Hence $\kappa_j\lesssim\Delta_j^{1/\gamma}$ at essentially
one gap scale.
Using a separate tail component for each candidate, with mass
$\pi_j$ and scale $s_{\mathrm{tail},j}$ satisfying
$\pi_js_{\mathrm{tail},j}^p\asymp1$, would contribute
$\sum_j\pi_js_{\mathrm{tail},j}^p\asymp K$ to the common
reference moment, violating a fixed class constant.
A matching lower bound for arbitrary gap vectors would require
a reference construction with tail components at several scales
or a different information argument.
\end{remark}

\section{Two-Fold Estimators and Fixed Threshold Multipliers}
\label{app:estimator-refinements}

The following corollaries cover symmetric two-fold estimation
and winsorization with a fixed threshold multiplier.
These implementations preserve the minimax exponents.
For $n\ge2$, let $m=\lfloor n/2\rfloor$ and form two deterministic
folds $\mathcal I_1$ and $\mathcal I_2$, each of size $m$,
discarding one observation per model when $n$ is odd.

\begin{corollary}[Symmetric two-fold synchronized evaluation]
\label{cor:symmetric-two-fold}
Let $\widehat\theta_j^{1\to2}$ be the synchronized estimator from
Appendix~\ref{app:sync-upper}, with RU minimizers fitted on $\mathcal I_1$, scores
evaluated on $\mathcal I_2$, and clipping level
$H_K=\sqrt{V_{\mathrm{sync}}m/\log(2K)}$.
Define $\widehat\theta_j^{2\to1}$ by interchanging the two folds,
and set
$\widehat\theta_j^{\mathrm{sym}}=
(\widehat\theta_j^{1\to2}+\widehat\theta_j^{2\to1})/2$.
There are constants $0<c,C<\infty$, depending only on the fixed class
constants, such that, for $n\ge c\log(2K)$,
\begin{equation}
  \sup_{P\in\cP_{K,p,r}}\E_P\max_{j\le K}
  |\widehat\theta_j^{\mathrm{sym}}-\theta_j(P)|
  \le C\sqrt{\frac{\log(2K)}n}.
  \label{eq:symmetric-two-fold-expected}
\end{equation}
Its selector has expected simple regret at most
$C\sqrt{\log(2K)/n}$.
For $\delta\in(0,1/2)$ and $n\ge c\log(4K/\delta)$, replacing
$\log(2K)$ in the clipping threshold by $\log(4K/\delta)$ gives
the deviation bound~\eqref{eq:sync-highprob} for
$(\widehat\theta_j^{\mathrm{sym}})_{j\in[K]}$,
with logarithmic factor $\log(4K/\delta)$.
\end{corollary}

\begin{proof}
Each direction obeys Theorem~\ref{thm:sync-upper}.  The triangle inequality
controls their average in expectation, and allocating failure probability
$\delta/2$ to each direction gives the deviation claim.  Each fitting fold
remains independent of its evaluation fold.
\end{proof}

\begin{corollary}[Fixed deterministic winsorization multiplier]
\label{cor:fixed-threshold-multiplier}
Fix $\lambda>0$ independently of $n$, $K$, the data, and the selected arm.
Set
$T_{\lambda,K}:=2Q+1+\lambda\{m/\log(2(K+1))\}^{1/d}$.
Let $\widehat\theta_j^{\lambda,1\to2}$ denote the estimator in
\eqref{eq:ind-estimator}, with RU minimizers fitted on $\mathcal I_1$, scores
evaluated on $\mathcal I_2$, and threshold $T_{\lambda,K}$.  Define
$\widehat\theta_j^{\lambda,2\to1}$ analogously and set
\[
  \widehat\theta_j^{\lambda,\mathrm{sym}}
  :=\frac{\widehat\theta_j^{\lambda,1\to2}
  +\widehat\theta_j^{\lambda,2\to1}}{2}.
\]
There is a constant $C_\lambda<\infty$, depending only on $\lambda$ and the
fixed class constants, such that the following bound holds for either
$\widehat\theta_j^{\lambda,1\to2}$
or $\widehat\theta_j^{\lambda,\mathrm{sym}}$; write
$\widehat\theta_j^\lambda$ for the selected version:
\begin{equation}
  \sup_{P\in\cP_{K,p,r}}\E_P\max_{j\le K}
  |\widehat\theta_j^\lambda-\theta_j(P)|
  \le C_\lambda\left\{\frac{\log(2K)}n\right\}^{\gamma(p,r)}.
  \label{eq:fixed-threshold-expected}
\end{equation}
For $\delta\in(0,1/2)$, replace $\log(2(K+1))$ in
$T_{\lambda,K}$ by $\log(4(K+1)/\delta)$.
Then, for either estimator version and every $P\in\cP_{K,p,r}$,
\[
  \Pp_P\!\left(
    \max_{j\le K}
    |\widehat\theta_j^\lambda-\theta_j(P)|
    >C_\lambda
    \left\{\frac{\log(4(K+1)/\delta)}{n}\right\}^{\gamma(p,r)}
  \right)\le\delta.
\]
\end{corollary}

\begin{proof}
Put $x=\log(2(K+1))/m$. The bound on estimation error
\eqref{eq:ind-master} is
$C\{T^{-a}+T^{1-p/2}x^{1/2}+Tx+x^{1/2}\}$.  For $x\le1$, the stated
threshold is within fixed $\lambda$-dependent multiples of $x^{-1/d}$;
the first two terms are $O_\lambda(x^\gamma)$, while
$1-1/d-\gamma=(1-p/r)/d>0$ and $\gamma<1/2$ make the remaining terms no
larger.  If $x>1$, the threshold, winsorized scores, and targets are bounded by
fixed class- and $\lambda$-dependent constants, which are absorbed by
$x^\gamma\ge1$.  The
expected bound for the symmetric version follows by the triangle inequality.
For the high-probability claim, put
$x_\delta=\log(4(K+1)/\delta)/m$, and let $c_{\mathrm{ind}}$
denote the constant $c$ in Theorem~\ref{thm:ind-upper}.
When $x_\delta\le2/c_{\mathrm{ind}}$, repeat its proof with
the modified threshold.
The Bernstein, RU-excess, and relative winsorization-bias bounds
give the same rate, with constants that may also depend on $\lambda$.
Apply these bounds with error probability $\delta/2$ in each
fold direction and take a union bound.
Otherwise, the same deterministic bound is absorbed by
$x_\delta^\gamma$, after enlarging $C_\lambda$.
\end{proof}

\section{Controlled Experiments}
\label{app:confirmatory-protocol}

\subsection{Scaling with Bounded Contrasts}
\label{app:direct-slope-comparison}

\paragraph{Design and inference.}
For $K=8$, $p=1.4$, $r=\infty$, and $\alpha=0.95$, we use the
noisy-contrast and remote-tail families from
Appendix~\ref{app:fixed-budget-lower}, with a common marginal
$p$th-moment bound of $2.4299107478$ and $B=1$.
In the independent family, $b=1$, $A=4s_{\mathrm{tail}}$, and
$\pi=(1-\alpha)^{(p+2)/2}s_{\mathrm{tail}}^{-p}$.
The symmetric two-fold rules in Appendix~\ref{app:estimator-refinements}
use $\lambda=2$ for independent sampling. The total budget is
$N=(K+1)n$, including the reference.
A separate pilot fixes five budgets for each protocol at each of
six gaps from $0.015$ to $0.045$. Each of these 60 cells uses
8,000 fresh replications for the analysis in Figure~\ref{fig:confirmatory-summary}.

Weighted isotonic regression fits PCS against budget, with replication
counts as weights. Interpolation in $\log N$ gives target budgets,
and least-squares slopes use $\log(1/\Delta)$ as the predictor.
Bonferroni-adjusted Clopper--Pearson bands across the 60 cells
\citep{clopper1934use} are passed through the same order-preserving fit and
interpolation. The upper band crosses first, giving the lower
budget bound. The slope is linear in the fitted log budgets, so its
bounds follow by choosing interval endpoints according to the sign
of each centered predictor. The difference interval is
$[b_{\ind}^--b_{\sync}^+,\,b_{\ind}^+-b_{\sync}^-]$. The intervals
jointly cover slopes of the isotonic-interpolated grid PCS curves
with probability at least 95\%, conditional on the pilot.
The difference interval is positive for each gap range at both
PCS targets ($0.90$ and $0.95$). The supplement records the frozen design, counts,
simulation reductions, and full slope and crossing results.

\paragraph{Finite-gap explanation.}
In the independent mixture above, let $F_0$ and $F_1$ denote
the loss distributions of a suboptimal candidate and the best
candidate, respectively. For $k=0,1$ and $Z\sim F_k$, the RU
score at the population quantile has variance
$V_k:=\tau^{-2}\Var[(Z-q_\alpha(Z))_+]$.
The population-quantile difference of independent mean RU scores
has variance $(V_0+V_1)/n$. The proxy $(V_0+V_1)/\Delta^2$ keeps
its standard deviation proportional to the gap. The proxy slope
is $2.658$ over the six gaps, close to the observed $2.636$.
At the tested remote scales, the quantile thresholds and unit
shift remain appreciable when computing the mixture's
positive-part moments. As $s_{\mathrm{tail}}\to\infty$,
$\Delta\asymp s_{\mathrm{tail}}^{-p}$ and
$V_0+V_1\asymp s_{\mathrm{tail}}^{2-p}$ give the limiting
budget exponent $(p+2)/p=17/7$.
We round the interpolated $N_{0.90}(\Delta)/(K+1)$ up to an even $n$.
At all six gaps, the probability of no remote observation in an
independent evaluation fold is $(1-\pi)^{n/2}<10^{-86}$.
The supplement's reproduction map locates the normalized budget curves.
The \texttt{experiments/finite\_gap} directory gives the moment
calculations and sensitivity to the ES level.

\subsection{Scaling with a Finite Contrast Moment}
\label{app:confirmatory-results}

With $r=2$, the synchronized family is unchanged. The independent
family sets $b=s_{\mathrm{tail}}^{p/2}$ and
$\pi=(1-\alpha)^{2/(2-p/2)}s_{\mathrm{tail}}^{-p}$, within the
same moment bounds. We use 1,000 replications in each of 72
pilot-selected cells. The simultaneous bands bracket the
crossings at tested budget endpoints.
At PCS $0.90$, the synchronized and independent slope estimates
are $1.856$ and $3.061$, with ranges $[0.732,2.787]$ and
$[2.299,3.832]$. The ranges contain $2$ and $20/7$, respectively,
and overlap. The same interval interpretation holds at PCS
$0.95$. The supplement gives both sets of crossings.

\subsection{Sampling Comparisons on Fixed Distributions}
\label{app:same-dgp}

Both comparisons fix $K=8$, $p=1.4$, $\alpha=0.95$, and
$\Delta=0.03$. Each protocol uses the same empirical ES selector
and $(K+1)n$ evaluations. Synchronized sampling draws joint losses.
Independent sampling draws from the product of the same marginals.
Sharing the reference stream across paired outcomes leaves it
independent of all candidate streams within the product protocol.

\paragraph{Remote-tail construction.}
We use $P_4^{\mathrm{rem}}$ from Appendix~\ref{app:fixed-budget-lower},
with $b=1$, $s_{\mathrm{tail}}=104.0080$, and $\pi=0.00150005$.
A separate pilot fixes $n=1{,}024$. In 1,000 fresh replications,
PCS rises from $0.134$ to $0.786$, a paired gain of
$0.652$ (95\% bootstrap CI $[0.619,0.685]$).
Synchronized selection succeeds exactly in the replications
containing a remote observation; otherwise all candidates tie
and the fixed tie rule misses the best.

\paragraph{Overlapping residuals.}
In the second construction, $L_0=H$ and $L_j=H+U_j$.
The common loss $H$ is $Z$ outside the remote component and
$s_{\mathrm{tail}}(4+Z)$ within it, where $Z$ is standard normal
and the remote probability is $s_{\mathrm{tail}}^{-p}$.
Conditional on the component, the residuals are independent of
$Z$ and of one another. They are uniform on $[-1,1]$ except that
the best candidate's remote residual has density
$(1-u/2)/2$ on $[-1,1]$.

Suppose a single observation is known to be remote and reveals
residuals $u_1,\ldots,u_8$. Under a uniform prior, the posterior
probability that $j$ is best is proportional to the likelihood
ratio $1-u_j/2$ relative to the uniform density.
Each ratio lies in $[1/2,3/2]$, so the largest posterior probability
is at most $(3/2)/(3/2+7\cdot1/2)=0.3$.

Setting $s_{\mathrm{tail}}\approx28.923$ gives the target gap.
At $n=1{,}024$, the paired regret reduction in 1,000 replications
is $0.00285$ (95\% bootstrap CI $[0.00180,0.00387]$).
The intervals at $n=64$ and $256$ include zero. At the diagnostic
budget $n=128$, 54 of the 358 synchronized replications containing
one remote record select the best candidate.
The supplementary results give the full budget curve and
conditional PCS counts.

\section{Estimator Comparisons and Robustness Checks}
\label{app:baselines}

\paragraph{Baseline comparisons.}
We compare estimators in nine settings per protocol on the same
replications and at the same budget. We fix $\lambda=2$ based
on a separate exploratory grid, requiring at least 90\% population
gap retention and minimizing the worst mean maximum error.
The synchronized baselines use the same clipped RU score differences
with the SySRs and covariance-adaptive elimination schedules
\citep{lyu2026sysrs,saad2023covariance}. The independent baselines
rank by empirical ES after clipping the losses, or by the median
of blockwise empirical ES after winsorization
\citep{kagrecha2020robust}.
The supplement gives the grids and estimator settings.

The synchronized PCS difference relative to SySRs--RU is $0.0004$
(95\% CI $[-0.0015,0.0022]$), and relative to covariance--RU it
is $0.0207$ ($[0.0130,0.0293]$).
The independent estimator and truncated empirical CVaR select
identically in the 2,700 replications. The independent estimator's
PCS gain over blockwise median ES is $0.1063$
($[0.0926,0.1204]$). These intervals use paired bootstrap
resampling within settings, with equal weight across settings.

\subsection{Clipping and Winsorization}
\label{app:diagnostics}

The scaling and baseline runs leave clipping and winsorization
inactive. To test active winsorization, we use
$L_j=C+\mu_j+U_j$, with a common Pareto factor of tail index $1.6$,
independent uniform $[-1,1]$ residuals, and a shift $-\Delta$ for
one uniformly selected best candidate.
The comparison uses the same observations, folds, and fitted
quantiles with and without truncation within each protocol.
Across six independent settings, winsorization changes
$0.0276\%$--$0.0310\%$ of losses and raises PCS by
$0.0453$--$0.3213$. All six simultaneous intervals, based on
the two discordant selection events, exclude zero.
At $\Delta=0.6$ and $n=100{,}000$, PCS rises from $0.4000$
to $0.7213$ and regret falls by $0.1928$
(simultaneous 95\% interval $[0.1628,0.2213]$).
Neither synchronized version clips a score, and both select
correctly in every replicate. The supplement gives all settings,
thresholds, and paired event counts.

\section{SOA Medical Insurance Claims Case Study}
\label{app:soa}

We predict annual total paid charges from claimant features
excluding identifiers, diagnoses, and components of the outcome.
Seven histogram gradient boosting configurations
\citep{pedregosa2011scikit} are trained on 1997 records, with the
1997 median as a reference. Section~\ref{sec:evidence-soa} gives
the absolute-error loss, prediction bounds, and contrast argument.
The budget $n=8{,}192$ for the original with-replacement experiment
is chosen on 1998 data before accessing the 1999 file.
The 1,000 held-out replications draw shared loss rows or independent
marginal samples uniformly with replacement from 1999.
The resulting inferences are conditional on that empirical population
of claimant-years. Pooling across insurers may introduce dependence.
The 95\% intervals use 10,000 paired bootstrap resamples.

Table~\ref{tab:soa-main} reports the primary outcomes.
The population quantiles are used only to compute the paired RU
variance ratios; the selector estimates quantiles from its own
sample. The leading ES gap is $0.530$ dollars, and the other
five gaps exceed one dollar. The supplement records model
hyperparameters, the pilot rule, held-out summaries, and the
individual ES and variance diagnostics.

\section{Language Model Benchmarks}
\label{app:llm-benchmarks}

We select 28 eligible models before inspecting their likelihoods
or scores, based on public weights, an official-provider flag, an
instruction or chat interface, 7--9 billion parameters, and complete bfloat16
item-level records for both tasks. The two references are the
earliest released eligible models, with canonical name breaking
ties. Each comparison ranks the other 27 models.
The loss is
$L_{i,j}=-s_{i,j,y_i}+\log\sum_c\exp(s_{i,j,c})$ for archived option
log-likelihoods $s_{i,j,c}$ and correct option $y_i$.
The full aligned loss matrix of each task defines the finite-population
ES targets in Section~\ref{sec:evidence-llm}. The supplement records
model revisions, prompting, and item alignment.

The with-replacement design counts $28n$ draws, including the
reference and repeated draws. Cached losses can serve repeated draws.
At $n=2{,}048$, empirical ES selects correctly in $0.982$--$0.983$
of synchronized ARC-Challenge replications and $0.881$--$0.887$
of independent replications, across the two references.
The gain is smaller on MMLU-Pro, especially with Mistral excluded.
Replacing empirical ES with the symmetric two-fold estimator changes
PCS by at most $0.005$ at this budget in each setting, with its
quantile and contrast bounds set from the complete loss matrix.
The supplement gives the full PCS curves and score diagnostics.
Appendix~\ref{app:evaluation-costs} gives the without-replacement design.

\section{Sampling without Replacement and Additional Evaluations}
\label{app:evaluation-costs}

The medical and benchmark comparisons use the same fixed loss matrices
and $0.95$ ES targets as Appendices~\ref{app:soa} and
\ref{app:llm-benchmarks}. The full matrix provides the regret benchmark.
Every setting uses 1,000 replications. Regret intervals are pointwise
95\% percentile-bootstrap intervals from 2,000 resamples of paired
replications; success probabilities use Wilson intervals.

\subsection{Sampling without Replacement}

For each candidate, draw $n$ inputs uniformly without replacement.
Synchronized sampling shares the input set. Independent sampling draws
separate sets, which may overlap. Empirical ES ranks the candidates
using fractional tail weights at the boundary and a fixed tie rule.
The cost is $Kn$ distinct candidate--input evaluations.

The paired 95\% intervals for the regret reductions in
Sections~\ref{sec:evidence-soa} and~\ref{sec:evidence-llm} are
$[3.812,4.481]$ dollars for medical claims, and
$[0.31189,0.41451]$ and $[0.35788,0.46055]$ nats on ARC-Challenge
with Mistral and OpenOrca excluded, respectively.
The corresponding MMLU-Pro intervals are $[-0.00292,0.00365]$
and $[0.00396,0.01346]$ nats.
For the medical tolerance comparison, success means
$\rho_{\widehat j}-\rho_\star\le1$ dollar.
The supplement's \texttt{evaluation\_without\_replacement.csv} gives
the full budget and tolerance grids.

\subsection{Additional Evaluations on Existing Records}

All procedures start from the same independent samples of $n_0$
records per candidate, using separate replications from the
preceding comparison. A candidate evaluation costs one unit and a
reference evaluation costs $c_{\mathrm{ref}}$ units. Additional
cost counts only missing candidate--input pairs or distinct new reference
inputs. Within a cap, additional independent samples are allocated
equally over candidates. Common-input sampling uses the longest
affordable prefix of a new random input order, reusing any initial
losses on those inputs.

For reference evaluation, let $\mathcal I_j^{(m)}$ be the first
$m$ inputs in candidate $j$'s initial sample. We choose the largest
$m\le n_0$ whose cost $c_{\mathrm{ref}}
\lvert\bigcup_j\mathcal I_j^{(m)}\rvert$ fits the cap.
The selector subtracts the reference empirical ES from the
candidate empirical ES on each of these prefixes.
The common-input and reference procedures rank using only their
selected inputs and fall back to the initial ranking if the cap
cannot support any such comparison.
At unit reference cost and cap $Kn_0$, reference evaluation relative
to adding independent samples reduces mean medical regret by
$2.270$ dollars (paired 95\% CI $[1.920,2.617]$), but raises
MMLU-Pro regret with Mistral excluded by $0.01512$ nats
($[0.01074,0.01967]$). The supplement gives actual costs and
results across caps, cost ratios, and initial sample sizes.

\begin{samepage}
\paragraph{Complete reference evaluation.}
For a post-hoc diagnosis, let $X_j$ be the estimation error for
candidate $j$'s ES gap to the population best. Let $Y_j$ be the
reference ES estimate on $j$'s inputs minus that on the best
candidate's inputs. With equal sample sizes $\E Y_j=0$, and
\begin{equation}
  \E[(X_j-Y_j)^2]-\E[X_j^2]
     =\E[Y_j^2]-2\E[X_jY_j].
  \label{eq:reference-gap-mse}
\end{equation}
\end{samepage}
For the closest competitor, the adjusted-to-unadjusted gap MSE
ratios on MMLU-Pro are $1.287$ and $1.871$ with Mistral and OpenOrca
excluded, respectively. At fixed population quantiles the gap
variance ratios are $1.325$ and $1.934$, so the deterioration
persists when quantile estimation is removed. These ratios use the
paired and marginal RU-score variances, with the common
finite-population variance factor canceled. On medical claims and
ARC-Challenge both ratios are below one. The supplement gives the
competitor and ranking-transition diagnostics.

\section{SPX Option-Hedging Case Study}
\label{app:spx-hedging}

\paragraph{Panel and losses.}
We use OptionMetrics end-of-day quotes and deltas for European,
PM-settled SPX calls and the corresponding index closes. At entry
we require 20--40 calendar days to expiry, absolute log moneyness
at most $0.02$, bid at least $0.10$ index points, relative spread
at most 30\%, positive implied volatility, and delta in $(0,1]$.
We choose the call closest to 30 days to expiry, breaking ties
by absolute log moneyness, relative spread, and contract identifier,
in that order. We retain the episode if both index closes and
a valid next-session quote for the same contract are available.
At exit the bid must be at least $0.05$ and the relative spread
at most 50\%, with contract identifier, strike, and expiry unchanged.
We use 1,258 episodes from 2013--2017 for development checks.
The test panel contains 1,925 starting dates from January 2, 2018
to August 28, 2025, with the last closing mark on August 29, 2025.

All five rules hedge the same short call. With entry and exit
midquotes $M_t,M_{t+1}$, index closes $S_t,S_{t+1}$, and entry delta
$\delta_t$, the loss in basis points of initial index notional is
\[
 L_{t,j}=10^4\frac{M_{t+1}-M_t-a_j\delta_t(S_{t+1}-S_t)}{S_t},
 \qquad a_j\in\{0.8,0.9,1.0,1.1,1.2\}.
\]
The baseline omits financing, dividends, and trading costs. The
cost sensitivity values the call at the entry bid and exit ask
and charges two basis points of hedge notional at each mark.

\paragraph{Evaluation design.}
Both protocols select by empirical $0.95$-ES with fractional tail
weights and a fixed tie order. Shared dates are one uniform sample
without replacement for all rules. Independent dates are sampled
separately for each rule. Both designs use $5n$ loss records.
Regret is the selected rule's full-panel ES minus the lowest
full-panel ES. For $n\in\{100,200,400,800\}$ we use prefixes of
the same permutations across budgets and share the $1.0$ rule's
permutation between protocols. The main comparison uses 10,000
paired repetitions, with seed $20261108$, and 2,000 paired bootstrap
resamples for percentile intervals conditional on the panel.

\paragraph{Diagnostics and sensitivity.}
At the primary budget in Section~\ref{sec:evidence-spx}, the
probability of correct selection rises from $0.4378$ to $0.6281$.
The common call liability cancels in same-date raw loss differences.
At full-panel quantiles, the variance of the paired RU-score
difference for the best and runner-up rules is $0.099$ times the
sum of their marginal score variances.
The paired regret reduction is positive at all four budgets.
At $n=400$, it remains positive in both time subsamples
(2018--2021 and 2022--August 2025, with both marks in the subsample),
with spreads at most 10\% at both marks, and with bid--ask and hedge
costs. Each check uses 5,000 paired repetitions and recomputes the
full-panel ES target for that setting. The reduction ranges from
$1.203$ to $1.464$ bp across the 31 omissions of all episodes
with either mark in a given quarter. Under the cost scenario it
is $1.357$ bp (conditional 95\% interval $[1.250,1.464]$).

\end{document}